\documentclass[letterpaper]{article} % DO NOT CHANGE THIS
\usepackage{aaai2027}  % DO NOT CHANGE THIS
\usepackage[hyphens]{url}  % DO NOT CHANGE THIS
\usepackage{graphicx} % DO NOT CHANGE THIS
\usepackage{natbib}  % DO NOT CHANGE THIS AND DO NOT ADD ANY OPTIONS TO IT
\usepackage{caption} % DO NOT CHANGE THIS AND DO NOT ADD ANY OPTIONS TO IT
\usepackage{algorithm}
\usepackage{algpseudocode}
\usepackage{array}
\usepackage{amsmath}
\usepackage{amsfonts}
\usepackage{booktabs}
\usepackage{multirow}
\usepackage{overpic}
\usepackage{subcaption}
\usepackage{nicefrac}
\usepackage{microtype}
\usepackage{textcomp} % for \textpm in text mode

\newcommand{\mstd}[2]{#1\scriptsize{\,\textpm\,#2}}

\usepackage{xcolor}
\usepackage{colortbl}
\definecolor{oursblue}{RGB}{232,242,252}

\title{TRACE: Continual Learning for Pretrained ECG Foundation Models}

\author{
    Wenhao Zhao\textsuperscript{\rm 1,\rm 2}\equalcontrib,
    Kanglei Zhou\textsuperscript{\rm 1}\equalcontrib,
    Yuyang Miao\textsuperscript{\rm 1},
    Liyuan Wang\textsuperscript{\rm 1}\corresponding
}
\affiliations{
    \textsuperscript{\rm 1}Tsinghua University  \,\,\, \textsuperscript{\rm 2}Huazhong Agricultural University\\
    liyuanwang@tsinghua.edu.cn
}

\begin{document}

\maketitle

\begin{abstract}
  Electrocardiogram (ECG) foundation models have shown strong transferability, yet real clinical deployment requires continual learning (CL) of evolving diagnostic labels, patient populations, and acquisition conditions. In this work, we study replay-free multi-label CL for pretrained ECG foundation models, where new diagnoses arrive sequentially and historical ECG records cannot be stored. Our analysis shows that this setting differs from classical vision-oriented pretrained CL: task-level prompts are too coarse for highly similar ECG diagnoses, frozen analytic classifiers provide stable but incomplete boundaries, and representation drift disrupts fine-grained waveform discrimination. Motivated by these findings, we propose \textbf{T}ask-invariant \textbf{R}epresentation \textbf{A}ugmentation for \textbf{C}ontinual \textbf{E}CG Diagnosis (\textbf{TRACE}). TRACE enriches frozen foundation representations with clinical morphology and lead-resolved multiscale waveform priors while maintaining a shared feature space throughout the task stream. It further introduces two analytic operating-point strategies: rank-preserving target-balanced regression for default decisions and label-wise operating-point refinement for final multi-label predictions. Experiments on a variety of ECG benchmarks and pretrained backbones show that TRACE consistently improves Macro-AUC and multi-label decision quality over representative CL baselines (e.g., improving Macro-AUC by 6.09–8.28 points on HuBERT-ECG).
\end{abstract}

\begin{links}
    \link{Code}{https://github.com/IMLfsv/TRACE}
\end{links}

\section{Introduction}

\begin{figure}[t]
    \centering
    \includegraphics[width=1\columnwidth]{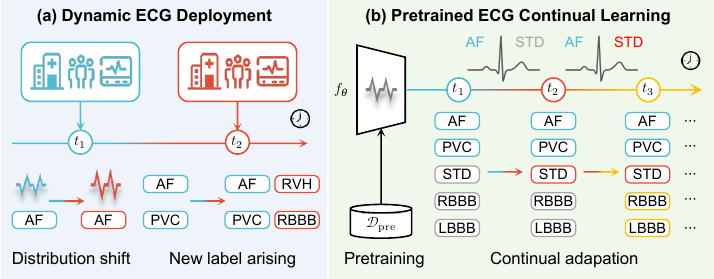}
\caption{
Continual learning for ECG foundation models.
}
    \label{fig:teaser}
\end{figure}

Cardiovascular diseases remain a major global health burden and the leading cause of death worldwide, accounting for an estimated 19.8 million deaths in 2022~\citep{who_cvd}. Electrocardiography (ECG), as a widely used non-invasive examination, plays a central role in cardiac screening, diagnosis, and long-term monitoring~\citep{nolin-lapalme_foundation_2026,gu_cardiac_2026}. Recent ECG foundation models suggest that large-scale pretraining provides transferable cardiac representations for diverse downstream diagnostic tasks~\citep{nolin-lapalme_foundation_2026,li2025ecgfounder,hu_deep_2025,gu_cardiac_2026}. However, real-world ECG deployment is \textbf{inherently dynamic}: patient populations, acquisition devices, recording conditions, disease stages, and diagnostic demands may continuously change, while new diagnostic categories can also emerge in clinical practice~\citep{kiyasseh_clinical_2021,ammour_lwf-ecg_2021,gao2023ecgcl}. A single stage of pretraining or adaptation is therefore insufficient for sustained clinical use. This motivates continual learning (CL) for ECG foundation models (Fig.~\ref{fig:teaser}), where the model must adapt to new diagnostic tasks while preserving previously acquired clinical competence.

% CL for ECG foundation models remains underexplored. Most existing methods are developed in vision- and object-centric settings, where pretrained representations often provide relatively stable category structures to preserve class centers and constrain representation drift~\citep{mcdonnell2023ranpac,wang2022l2p,wang2022dualprompt,yan2026flyprompt}. However, ECG records follow a different representation structure: labels denote clinical states reflected by cardiac electrical activity and abnormal waveform patterns~\citep{wagner_ptb-xl_2020,xie_computational_2020}. These states may vary across patients, devices, noise levels, and lead placement, and often exhibit gradual or overlapping manifestations~\citep{ding_advances_2025,xie_computational_2020,kania_effect_2013}, resulting in high intra-class heterogeneity, high inter-class similarity, and fine-grained dependence on local waveform morphology~\citep{tian2024ked,mckeen2025ecgfm,sharma2025ecgnestfm} (see Fig. \ref{fig:benchmark_all}). Besides, ECG pretraining corpora inherit the long-tailed distribution of clinical diseases. Directly transferring vision-oriented CL methods may preserve only coarse pretrained structures, failing to supplement the fine-grained waveform evidence required to distinguish highly similar diagnoses or to compensate for the uneven diagnostic support of long-tailed disease prevalence (see Fig. \ref{fig:benchmark_all}).\footnote{Due to the page limit, we present a comprehensive overview of related work in supplementary materials. %~\ref{sec:related_work}.
% }

\begin{figure*}[t]
    \centering
    \includegraphics[width=0.95\textwidth]{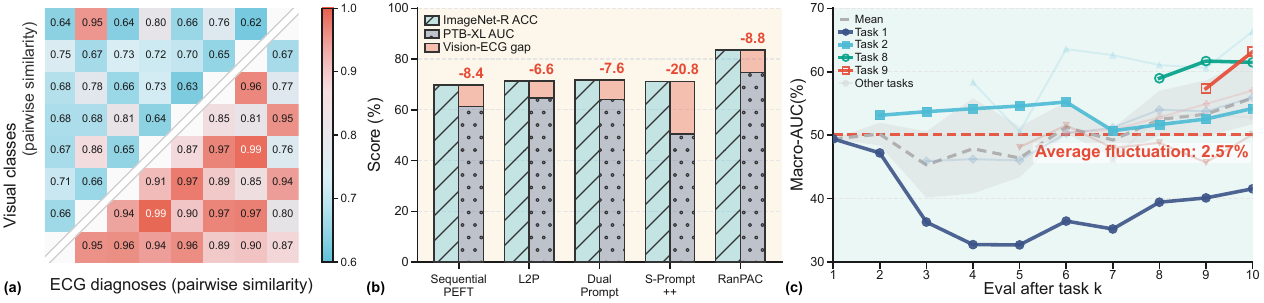}
    \caption{
    Key observations under sequential ECG setting.
    (a) compares pairwise class similarity on the subsets with the lowest average pairwise similarity in vision and ECG benchmarks.
    (b) summarizes the overall performance split among representative CL baselines.
    (c) shows task-wise AUC trajectories of sequential linear probing on frozen pretrained ECG representations.
    }
    \label{fig:benchmark_all}
\end{figure*}

CL for ECG foundation models remains underexplored. Most existing methods are developed in vision- and object-centric settings, where pretrained representations often provide stable category structures to preserve class centers and constrain representation drift~\citep{mcdonnell2023ranpac,wang2022l2p,wang2022dualprompt,yan2026flyprompt}. However, ECG records follow a different representation structure: labels denote clinical states reflected by cardiac electrical activity and abnormal waveform patterns~\citep{wagner_ptb-xl_2020,xie_computational_2020}. These states may vary across patients, devices, noise levels, and lead placement, and often exhibit gradual or overlapping manifestations~\citep{ding_advances_2025,xie_computational_2020,kania_effect_2013}, resulting in high intra-class heterogeneity, high inter-class similarity, and fine-grained dependence on local waveform morphology~\citep{tian2024ked,mckeen2025ecgfm,sharma2025ecgnestfm} (see Fig. \ref{fig:benchmark_all}). Besides, ECG pretraining corpora inherit the long-tailed distribution of clinical diseases. Directly transferring vision-oriented CL methods may preserve only coarse pretrained structures, failing to supplement the fine-grained waveform evidence required to distinguish similar diagnoses or compensate for the uneven diagnostic support of long-tailed disease prevalence (see Fig. \ref{fig:benchmark_all}).\footnote{Due to the page limit, we present a comprehensive overview of related work in supplementary materials.}

% \begin{figure}[t]
%     \centering
%     \includegraphics[width=1\columnwidth]{figures/teaser.pdf}
% \caption{
% Continual learning for ECG foundation models.
% }
%     \label{fig:teaser}
% \end{figure}

To clarify this challenge, we examine representative CL methods and obtain the following key observations. \textbf{First}, prompt-based conditioning fails to resolve fine-grained ECG ambiguity: prompt routing collapses as tasks accumulate, and even oracle prompt selection cannot reliably separate highly similar diagnoses. \textbf{Second}, statistics-based analytic methods provide useful boundary stability, but the frozen representation remains incomplete. Moreover, directly sharpening high-similarity boundaries is unreliable under sequential multi-label evidence. \textbf{Third}, sequential parameter-efficient fine-tuning (PEFT) improves local adaptation but breaks the shared feature coordinates required by analytic accumulation, and its gains on current labels are not consistently compatible with historical or co-occurring diagnoses. These observations suggest that CL for ECG foundation models should preserve a stable analytic decision space while exposing additional task-invariant physiological evidence, rather than relying on coarse task conditioning, aggressive boundary reshaping, or repeated adaptation of the representation.

Motivated by these observations, we propose \textbf{T}ask-invariant \textbf{R}epresentation \textbf{A}ugmentation for \textbf{C}ontinual \textbf{E}CG Diagnosis (\textbf{TRACE}). Instead of relying on task-level PEFT or session-wise backbone adaptation, TRACE constructs an expanded task-invariant representation before CL begins. It couples frozen foundation-model views with two ECG-specific priors: a clinical morphology prior that summarizes rate, interval, axis, and waveform measurements, and a lead-resolved multiscale waveform prior that exposes localized morphology across temporal scales. Since all backbone parameters and projection operators remain fixed throughout CL, historical and current samples are represented in a shared coordinate system, allowing analytic statistics to be accumulated without storing ECG records. %On top of this stable representation, TRACE introduces rank-preserving target-balanced regression to correct label imbalance while retaining the discriminative ordering of the raw analytic solution, followed by label-wise operating-point refinement to handle heterogeneous diagnostic thresholds in ECG prediction.
On top of this stable representation, TRACE introduces two analytic decision strategies: rank-preserving target-balanced regression to address imbalance-related decision bias while retaining the discriminative ordering of the raw analytic solution, and label-wise operating-point refinement to handle the heterogeneous diagnostic thresholds encountered in multi-label ECG prediction.

We evaluate TRACE on representative ECG benchmarks (PTB-XL, Georgia, and ECG-Arrhythmia) and pretrained ECG backbones under a strict replay-free CL protocol. Across all backbone-dataset combinations, TRACE achieves the best final Macro-AUC among state-of-the-art CL baselines (e.g., improving Macro-AUC by 6.09--8.28 percentage points on HuBERT-ECG). Further analyses show that its performance gains come from complementary ECG-prior views that improve hard and minority diagnoses, together with rank-preserving and label-wise calibration steps that translate stable analytic scores into more reliable multi-label decisions.

\begin{figure*}[t]
    \centering
    \includegraphics[width=0.95\textwidth]{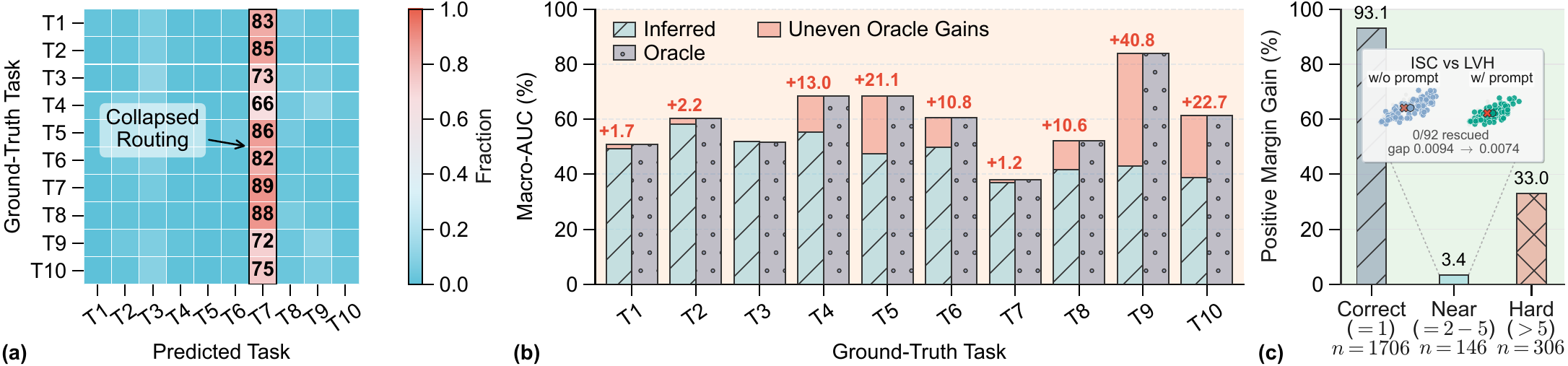}
    \caption{
    Limitations of prompt-based conditioning.
    (a) Final routing confusion shows that inferred prompts collapse toward a few task branches.
    (b) Oracle routing provides uneven and limited Macro-AUC gains, suggesting that routing errors are only part of the bottleneck.
    (c) Prompt gains mainly occur on already-correct samples, while near-miss cases are rarely rescued.
    Groups are defined by the pre-prompt ground-truth rank: Correct $=1$, Near $=2$--$5$, and Hard $>5$.
    }
    \vspace{-0.1cm}
    \label{fig:prompt_limitations}
\end{figure*}

\section{Preliminaries}

\subsection{Problem Formulation}

We consider strict replay-free CL for pretrained ECG foundation models. Let $\mathcal{Y}=\{1,\ldots,C\}$ denote the complete label space, which is introduced over a sequence of $T$ tasks. At task $t$, let $D_t=\{(x_{n,t},y_{n,t})\}_{n=1}^{N_t}$ denote the current dataset, where $x_{n,t}$ is a 12-lead ECG record and $y_{n,t}\in\{0,1\}^{C}$ is its complete multi-label annotation.
The learner receives only the current ECG records and target entries in the revealed set $\mathcal{Y}_{\leq t}=\bigcup_{i=1}^{t}\mathcal{Y}_i$, while future labels are masked rather than treated as negatives.
Each ECG record is assigned to one task and enters the data stream only once, without storing historical ECG records or instance-level historical features. Evaluation is task-agnostic over $\mathcal{Y}_{\leq t}$, without task identity at inference time. We use Macro-AUC and backward transfer (BWT) as the primary evaluation metrics. Implementation details are provided in the supplementary material. %~\ref{app:protocol}.

\subsection{Empirical Analysis}
\label{sec:empirical_analysis}

We first characterize CL for pretrained ECG foundation models under sequentially introduced diagnostic labels. As shown in Fig.~\ref{fig:benchmark_all}, ECG diagnoses exhibit much higher pairwise similarity than visual classes, indicating that diagnostic labels are more entangled in the pretrained representation space. This makes newly introduced diagnostic labels more likely to overlap with previous ones, so small changes in representation or decision boundaries may affect multiple labels simultaneously. Consistently, under their respective evaluation metrics, representative CL methods exhibit greater performance degradation on the ECG benchmark PTB-XL than on the vision benchmark ImageNet-R, and sequential linear probing produces fluctuating task-wise AUC trajectories as new labels arrive. These results suggest that high diagnostic overlap, fragile boundaries, and fine-grained waveform dependence characterize continual ECG diagnosis.

\medskip
\noindent\textbf{Finding 1: Task-level conditioning is too coarse for ECG discrimination.}
Prompt-based CL methods condition pretrained models by selecting task- or context-specific prompts. This can be effective when task contexts roughly align with separable visual categories, but ECG diagnoses often differ through subtle, lead-dependent, or temporally localized morphology rather than clearly separable task contexts. We analyze S-Prompt++ because its explicit routing mechanism allows us to distinguish routing errors from the discriminative effect of the selected prompt. As shown in Fig.~\ref{fig:prompt_limitations}, the final routing accuracy drops to $0.1233$, with predictions collapsing toward a few task branches. However, routing is not the only bottleneck: even oracle routing yields limited and uneven Macro-AUC gains across tasks, indicating that the correct prompt does not necessarily expose the waveform evidence needed to separate similar diagnoses. Prompt gains also concentrate on already-correct samples, while near-miss cases are rarely rescued and the decision gap of a representative high-similarity pair remains small. Thus, identifying the task context is insufficient for fine-grained ECG discrimination.

\begin{figure}[t]
    \centering
    \includegraphics[width=\columnwidth]{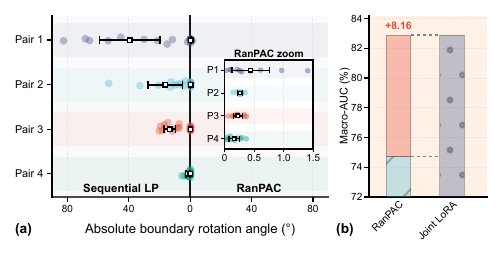}
    \caption{
    Boundary stability and residual performance gap.
    (a) Sequential LP shows substantially larger boundary rotation than RanPAC.
    (b) However, RanPAC still trails joint LoRA by 8.16 Macro-AUC points.
    }
    \label{fig:find2_nonmi_pair}
\end{figure}

\medskip
\noindent\textbf{Finding 2: Frozen analytic boundaries are stable but incomplete.}
Statistics-based CL methods avoid backbone updates and preserve decision boundaries in a fixed representation space. As shown in Fig.~\ref{fig:find2_nonmi_pair}, sequential linear probing induces large boundary rotations on representative hard class pairs, whereas RanPAC keeps the boundaries substantially more stable. This explains why frozen analytic methods are strong replay-free anchors for continual ECG diagnosis. However, stability alone does not expose all diagnostic evidence: RanPAC reaches a Macro-AUC of $0.7472\pm0.0204$, still below the joint-training reference of $0.8288\pm0.0252$ with LoRA, leaving an $8.16$-point gap. This suggests that the frozen representation remains stable but lacks the fine-grained physiological evidence needed for diagnosis.

\begin{figure}[t]
    \centering
    \includegraphics[width=\columnwidth]{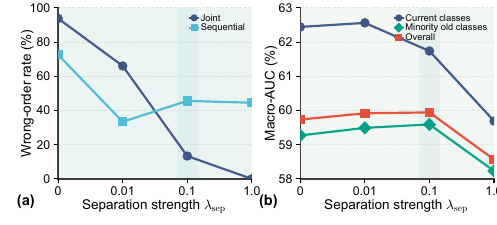}
    \caption{
    Effects of uniform boundary correction.
    (a) Wrong-order rate of high-similarity pairs versus separation strength $\lambda_{\mathrm{sep}}$. Joint learning improves steadily, whereas CL benefits only from weak separation.
    (b) Under CL, stronger separation reduces Macro-AUC for current, minority-old, and all observed classes, indicating a trade-off between boundary refinement and continual stability.
}
    \label{fig:boundary_sharpening}
\end{figure}

A natural response is to explicitly sharpen the boundaries between high-similarity diagnoses, but this is unreliable for ECG due to its heterogeneous label relations: some diagnoses compete for similar waveform evidence, whereas others may co-occur or share clinically meaningful morphology. As shown in Fig.~\ref{fig:boundary_sharpening}, stronger separation improves pairwise ordering under joint training, but in CL only a weak constraint gives limited benefit, while stronger separation harms current, minority-old, and overall performance. Therefore, analytic boundary stability should be retained, but residual confusion cannot be solved by uniformly reshaping ECG boundaries under incomplete sequential evidence.

\begin{figure}[t]
    \centering
    \includegraphics[width=\columnwidth]{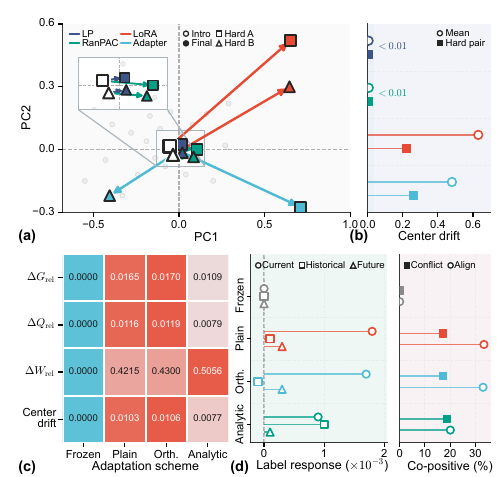}
    \caption{
    Representation and analytic consistency under CL.
    (a) Class-center displacement on representative hard pairs.
    (b) Mean center drift across adaptation routes.
    (c) Relative differences between online mixed statistics and
    oracle statistics recomputed under the final feature mapping.
    (d) Local-global consistency of positive-label score changes.
    }
    \label{fig:peft_compatibility}
\end{figure}

\medskip
\noindent\textbf{Finding 3: Stabilized PEFT does not guarantee multi-label compatibility.}
Sequential PEFT can adapt the representation to new diagnoses, but it also changes the feature coordinates on which historical analytic statistics depend. Fig.~\ref{fig:peft_compatibility}(a)-(b) shows that LoRA- and adapter-based sequential fine-tuning produce much larger class-center drift than frozen-representation routes, especially on hard class pairs. Although orthogonal or analytic-sensitive constraints can reduce selected forms of drift, they do not ensure that statistics collected across tasks remain compatible in a common coordinate system. In Fig.~\ref{fig:peft_compatibility}(c), analytic-sensitive protection reduces the discrepancies of $G$ and $Q$, but the resulting classifier discrepancy remains substantial, with $\Delta W_{\mathrm{rel}}=0.5056$.

The multi-label nature of ECG further amplifies this problem. A recording may contain evidence for historical, current, and future diagnoses, and different labels can share rhythm, lead regions, or local morphology. As shown in Fig.~\ref{fig:peft_compatibility}(d), PEFT variants improve current positive labels, but the gains do not consistently transfer to historical or future positives. Even analytic-sensitive protection leaves a co-positive conflict rate of $18.67\%$ across tasks. Therefore, reducing representation drift alone~\citep{zhou2024magr,zhou2026magrpp} is insufficient: CL requires both common-coordinate analytic consistency and globally compatible multi-label updates.

\medskip
\noindent\textbf{Implication.}
These findings suggest that an effective ECG continual learner can retain analytic learning as a stable replay-free anchor, avoid aggressive boundary reshaping under incomplete sequential evidence, and enrich the representation with fine-grained physiological information without changing the feature coordinates over time. %This motivates our task-invariant representation augmentation design, which improves diagnostic evidence while preserving a shared analytic decision space across the entire task stream.
This motivates our task-invariant representation augmentation design. Further fixed-score analysis in Appendix H shows that raw analytic scores can retain useful ranking yet overpredict positives under imbalanced multi-label supervision, motivating operating-point adaptation from accumulated statistics.

\begin{figure}[t]
   \centering
    \includegraphics[width=\columnwidth]{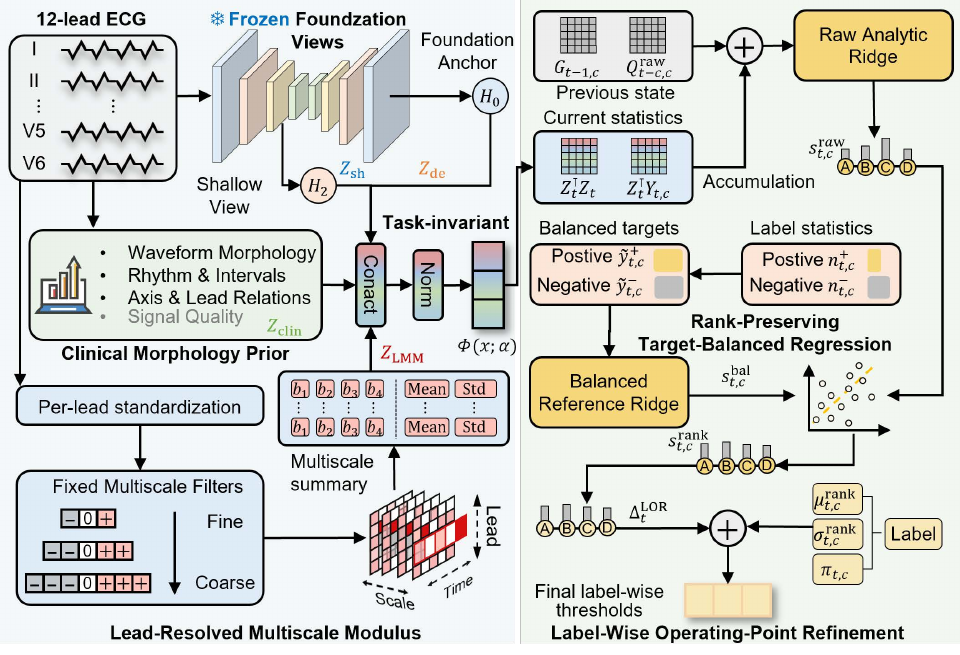}
    \caption{
Overview of TRACE, which integrates frozen foundation views and ECG-specific priors into a task-invariant representation, with Rank-TBR as a default operating-point strategy and LOR for final decisions.
}
    \label{fig:framework}
\end{figure}

\section{Method}
\label{chapter:method}

Motivated by the empirical findings, we propose \textbf{T}ask-invariant \textbf{R}epresentation \textbf{A}ugmentation for \textbf{C}ontinual \textbf{E}CG Diagnosis (\textsc{\textbf{TRACE}}), which exploits task-invariant ECG priors to construct a richer feature space before CL and maintains this shared space as the diagnostic label space expands (Fig.~\ref{fig:framework}).

\subsection{ECG-Prior-Guided Frozen Multi-Scale Expansion}
\label{sec:fmse}
At task $t$, supervision is limited to $\mathcal{Y}_{\leq t}$. In contrast, physiological measurements, lead
organization, and multiscale waveform structures remain meaningful
throughout the task stream. We therefore introduce Frozen Multi-Scale Expansion
(FMSE), which combines stable foundation-model representations with
fixed ECG-specific prior coordinates. All projection operators introduced below are fixed before continual learning begins, providing a stable coordinate space for continual adaptation without additional parameter updates.

\paragraph{Frozen foundation views.}
Let $H^{(0)}(x)$ denote the encoder-input sequence produced by the frozen ECG foundation model, and let $H^{(2)}(x)$ denote the sequence after its first two frozen Transformer blocks. We extract two foundation views:
\begin{equation}
\begin{aligned}
z_{\mathrm{de}}
&=
\operatorname{Norm}\!\left(
\rho_{\mathrm{de}}
\operatorname{Pool}\!\left(H^{(0)}(x)\right)
\right),\\
z_{\mathrm{sh}}
&=
\operatorname{Norm}\!\left(
R_{\mathrm{sh}}
\operatorname{Pool}\!\left(H^{(2)}(x)\right)
\right).
\end{aligned}
\label{eq:frozen_views}
\end{equation}
Here, $\rho_{\mathrm{de}}$ and $R_{\mathrm{sh}}$ are fixed projection
operators. $z_{\mathrm{de}}$ and $z_{\mathrm{sh}}$ preserve complementary representations from different network depths without updating the backbone as new tasks arrive: $z_{\mathrm{de}}$ provides a stable foundation anchor before Transformer encoding, whereas $z_{\mathrm{sh}}$ incorporates early contextual information while retaining waveform details before deeper abstraction for downstream ECG representation learning. %The fixed projections follow the training-free representation principle used in analytic CL~\citep{mcdonnell2023ranpac}.

\paragraph{Clinical morphology prior.}
Frozen foundation views retain rich latent representations, but
clinically established physiological measurements are not necessarily
exposed as accessible coordinates for an analytic classifier. We
therefore introduce a lightweight Clinical Morphology Prior (CMP),
denoted by $m(x)$, which summarizes rhythm and interval statistics,
waveform morphology, inter-lead relations, and signal quality:
\begin{equation}
z_{\mathrm{clin}}
=
\operatorname{Norm}\!\left(
R_{\mathrm{clin}}
\operatorname{Norm}\!\left(m(x)\right)
\right),
\end{equation}
where $R_{\mathrm{clin}}$ is a fixed projection. CMP thus provides a
compact and interpretable summary of global physiological state without
introducing trainable parameters.

\paragraph{Lead-Resolved Multiscale Modulus.}
CMP summarizes global physiological measurements, but its compact
representation may suppress localized waveform variations that
distinguish morphologically similar diagnoses. We further complement it
with a Lead-Resolved Multiscale Modulus (LMM) descriptor, preserving where waveform changes occur and the temporal scales at which they occur.

Inspired by fixed wavelet-modulus representations
\citep{mallat2012group,bruna2013invariant} and their use in multi-label
ECG classification~\citep{ecgscatter2020}, we employ fixed zero-mean difference filters
$\{\psi_k\}_{k\in\mathcal{K}}$ across multiple temporal scales. For the standardized signal
$\widetilde{x}_l$ of lead $l$, 
$r_{l,k} = \left| \widetilde{x}_l \ast \psi_k \right|$ with $k\in\mathcal{K}$. The multiscale representation is
constructed as
\begin{equation}
\begin{aligned}
d_{\mathrm{ms}}(x)
&=
\operatorname{Concat}_{l,k}\!\left[
\operatorname{Pool}_{4}(r_{l,k});
\operatorname{Mean}(r_{l,k});
\operatorname{Std}(r_{l,k})
\right],\\
\end{aligned}
\end{equation}
\begin{equation}
\begin{aligned}
z_{\mathrm{ms}}
&=
\operatorname{Norm}\!\left(
R_{\mathrm{ms}}d_{\mathrm{ms}}(x)
\right),
\end{aligned}
\end{equation}
where $R_{\mathrm{ms}}$ is a fixed projection. %LMM preserves lead identity and exposes fine-grained waveform variations across multiple temporal scales. 
CMP and LMM therefore encode complementary ECG priors: CMP provides an interpretable summary of global physiological state, whereas LMM preserves localized, lead-specific, and multiscale
morphological variations across ECG signals.

\paragraph{Task-invariant joint representation.}
The four views are independently normalized and fused as
\begin{equation}
\Phi(x;\alpha)
=
\operatorname{Norm}\!\left(
\left[
z_{\mathrm{de}};
z_{\mathrm{clin}};
\alpha z_{\mathrm{sh}};
\alpha z_{\mathrm{ms}}
\right]
\right),
\label{eq:fmse_joint}
\end{equation}
where $\alpha>0$ is a shared expansion coefficient controlling the
relative contributions of the shallow contextual and multiscale
morphology views. We select $\alpha$ once using the validation split and use the same
value throughout the task stream. All foundation-model parameters, ECG descriptors, and projection operators remain fixed. Consequently, $\Phi(\cdot;\alpha)$ enriches the available diagnostic evidence while preserving a single shared mapping across the entire continual-learning stream.

\subsection{Rank-Preserving Target-Balanced Regression}
\label{sec:rank_tbr}

Given Eq.~\eqref{eq:fmse_joint}, let
$Z_t=[\Phi(x_1^t;\alpha),\ldots,\Phi(x_{N_t}^t;\alpha)]^\top$
be the current feature matrix. To exclude future-label supervision, we
maintain reveal-time statistics separately for each observed label
$c\in\mathcal{Y}_{\leq t}$:
\begin{equation}
\begin{aligned}
G_{t,c}
&=G_{t-1,c}+Z_t^\top Z_t,\\
q_{t,c}^{\mathrm{raw}}
&=q_{t-1,c}^{\mathrm{raw}}+Z_t^\top y_{t,c},\\
w_{t,c}^{\mathrm{raw}}
&=(G_{t,c}+\lambda I)^{-1}q_{t,c}^{\mathrm{raw}}.
\end{aligned}
\label{eq:raw_statistics}
\end{equation}
Statistics associated with unrevealed labels remain unchanged.

The raw solution retains the discriminative ordering induced by the
observed targets. However, ECG records exhibit a dominant negative
background and strongly varying positive prevalence across diagnostic
labels. We therefore introduce Rank-Preserving Target-Balanced
Regression (Rank-TBR). Let $h_{t,c}$ and $\pi_{t,c}$ denote the
cumulative feature sum and positive prevalence of label $c$,
respectively. We construct a balanced analytic reference as
\begin{equation*}
q_{t,c}^{\mathrm{bal}}
=
\mathcal{B}_{\gamma,\kappa}
\left(
q_{t,c}^{\mathrm{raw}},h_{t,c},\pi_{t,c}
\right),
~
w_{t,c}^{\mathrm{bal}}
=
(G_{t,c}+\lambda I)^{-1}q_{t,c}^{\mathrm{bal}},
\label{eq:balanced_solution}
\end{equation*}
where $\mathcal{B}_{\gamma,\kappa}$ applies prevalence-dependent
positive--negative reweighting and clipping, as detailed in Appendix B.

For each observed label, Rank-TBR approximates the balanced score by a
positive affine transformation of the raw score and transfers only its
equivalent zero-crossing displacement:
\begin{equation}
\begin{aligned}
(a_{t,c},b_{t,c})
=
\arg\min_{a>0,b}
\mathbb{E}_{t,c}
\left[
\left(
s_{t,c}^{\mathrm{bal}}
-a s_{t,c}^{\mathrm{raw}}-b
\right)^2
\right],\\
\delta_{t,c}^{\mathrm{TBR}}
=\frac{b_{t,c}}{a_{t,c}},
\quad
s_{t,c}^{\mathrm{rank}}(x)
=
\Phi(x;\alpha)^\top w_{t,c}^{\mathrm{raw}}
+\delta_{t,c}^{\mathrm{TBR}}.
\end{aligned}
\label{eq:rank_affine_fit}
\end{equation}
Here, \(\mathbb{E}_{t,c}\) is evaluated in closed form from the cumulative reveal-time statistics. Rather than replacing the raw analytic solution, Rank-TBR transfers only the decision displacement from the balanced reference. It thus preserves within-label ranking and supplies a default operating point without searching thresholds at each learning session.

\subsection{Label-Wise Operating-Point Refinement}
\label{sec:lor}

While Rank-TBR provides a statistics-derived default operating point, Label-Wise Operating-Point Refinement (LOR) uses accumulated label statistics and limited validation feedback to refine binary decisions without independently fitting each label threshold. For each observed label
$c$, let $\mu_{t,c}^{\mathrm{rank}}$ and
$\sigma_{t,c}^{\mathrm{rank}}$ denote the mean and standard deviation
of its Rank-TBR scores. Since Rank-TBR applies an additive shift,
$\sigma_{t,c}^{\mathrm{rank}}=\sigma_{t,c}^{\mathrm{raw}}$.
Under a Gaussian score approximation, the prevalence-matched base
operating point is
\begin{equation}
\theta_{t,c}^{\mathrm{base}}
=
\mu_{t,c}^{\mathrm{rank}}
+
F_{\mathcal N}^{-1}
\left(1-\pi_{t,c}\right)
\sigma_{t,c}^{\mathrm{rank}},
\label{eq:lor_base}
\end{equation}
where $F_{\mathcal N}^{-1}$ denotes the inverse cumulative distribution function of a standard normal random variable.

A shared residual correction $\Delta_t^{\mathrm{LOR}}$ is selected on
the current-task validation split using only revealed-label targets. For each $c\in\mathcal{Y}_{\leq t}$, the final operating point and
prediction are
\begin{equation}
\begin{aligned}
\theta_{t,c}^{\mathrm{LOR}}
&=
\theta_{t,c}^{\mathrm{base}}
+
\Delta_t^{\mathrm{LOR}},\\
\widehat y_{t,c}(x)
&=
\mathbb{I}
\left[
s_{t,c}^{\mathrm{rank}}(x)
>
\theta_{t,c}^{\mathrm{LOR}}
\right].
\end{aligned}
\label{eq:final_prediction}
\end{equation}
Although $\Delta_t^{\mathrm{LOR}}$ is shared within a session, LOR
remains label-wise because its final operating points depend on the
label-specific score moments and prevalence.

Overall, \textsc{TRACE} combines frozen ECG-prior representations with two analytic operating-point strategies. Rank-TBR provides a rank-preserving default adjustment from a balanced reference without per-session threshold search, whereas LOR uses accumulated label statistics and a shared validation correction. Under LOR, centering the scores cancels the displacement introduced by Rank-TBR.

\begin{table*}[th]
\centering

{\small
\setlength{\tabcolsep}{1mm}

\resizebox{\linewidth}{!}{
\begin{tabular}{@{}lllrrrrrr@{}}
\toprule
\multirow{2.5}{*}{\textbf{PTM}}
& \multirow{2.5}{*}{\textbf{Type}}
& \multirow{2.5}{*}{\textbf{Method}}
& \multicolumn{2}{c}{\textbf{PTB-XL}}
& \multicolumn{2}{c}{\textbf{Georgia}}
& \multicolumn{2}{c}{\textbf{ECG-Arrhythmia}} \\
\cmidrule(lr){4-5}
\cmidrule(lr){6-7}
\cmidrule(lr){8-9}
& &
& \textbf{Macro-AUC} $(\uparrow)$
& \textbf{BWT-AUC} $(\uparrow)$
& \textbf{Macro-AUC} $(\uparrow)$
& \textbf{BWT-AUC} $(\uparrow)$
& \textbf{Macro-AUC} $(\uparrow)$
& \textbf{BWT-AUC} $(\uparrow)$ \\
\midrule

\multirow{14}{*}{HuBERT-ECG}
& \multirow{2}{*}{Naive}
& Joint Linear Probe
& \mstd{65.95}{1.99}
& ---
& \mstd{54.08}{1.44}
& ---
& \mstd{68.72}{1.08}
& --- \\

&
& Sequential Linear Probe
& \mstd{57.67}{0.92}
& \mstd{$-$1.47}{4.70}
& \mstd{56.92}{1.75}
& \mstd{$-$0.27}{3.87}
& \mstd{59.66}{0.86}
& \mstd{$-$1.12}{1.11} \\
\cmidrule(lr){2-9}

& \multirow{3}{*}{Prompt}
& L2P~\citep{wang2022l2p}
& \mstd{58.12}{0.28}
& \mstd{$-$1.29}{4.88}
& \mstd{55.26}{1.54}
& \mstd{\phantom{+}0.46}{3.85}
& \mstd{58.69}{0.38}
& \mstd{$-$0.17}{0.98} \\

&
& DualPrompt~\citep{wang2022dualprompt}
& \mstd{56.90}{0.65}
& \mstd{$-$2.56}{4.21}
& \mstd{55.63}{1.56}
& \mstd{$-$0.44}{3.80}
& \mstd{58.96}{0.82}
& \mstd{$-$0.24}{0.80} \\

&
& S-Prompt++~\citep{wang2022sprompts}
& \mstd{54.61}{1.94}
& \mstd{$-$2.02}{0.79}
& \mstd{51.23}{1.63}
& \mstd{$-$0.21}{1.95}
& \mstd{53.65}{0.24}
& \mstd{$-$1.00}{1.20} \\
\cmidrule(lr){2-9}

& \multirow{3}{*}{Statistics}
& SimpleCIL~\citep{zhou2023simplecil}
& \mstd{53.08}{0.26}
& \mstd{\phantom{+}2.29}{0.85}
& \mstd{51.57}{1.42}
& \mstd{\phantom{+}0.12}{0.75}
& \mstd{54.06}{0.51}
& \mstd{\phantom{+}1.52}{0.35} \\

&
& RanPAC~\citep{mcdonnell2023ranpac}
& \mstd{74.72}{2.04}
& \mstd{$-$1.93}{2.23}
& \mstd{69.23}{1.22}
& \mstd{$-$2.10}{1.89}
& \mstd{74.36}{0.71}
& \mstd{$-$1.94}{0.71} \\

&
& Fly-CL~\citep{zou2026flycl}
& \mstd{68.37}{0.56}
& \mstd{\phantom{+}0.22}{2.53}
& \mstd{63.32}{1.28}
& \mstd{$-$1.67}{1.56}
& \mstd{67.85}{0.48}
& \mstd{\phantom{+}1.00}{1.09} \\
\cmidrule(lr){2-9}

& \multirow{5}{*}{Other PEFT}
& MOS~\citep{sun2025mos}
& \mstd{54.58}{3.04}
& \mstd{$-$4.39}{3.37}
& \mstd{55.85}{2.51}
& \mstd{$-$0.04}{0.78}
& \mstd{57.49}{5.22}
& \mstd{\phantom{+}0.52}{4.47} \\

&
& CL-LoRA~\citep{he2025cllora}
& \mstd{59.70}{2.47}
& \mstd{\phantom{+}2.39}{1.97}
& \mstd{55.89}{1.32}
& \mstd{\phantom{+}2.04}{0.86}
& \mstd{58.50}{0.18}
& \mstd{\phantom{+}3.49}{0.27} \\

&
& TUNA~\citep{wang2025tuna}
& \mstd{60.04}{2.17}
& \mstd{$-$2.77}{3.55}
& \mstd{58.82}{1.20}
& \mstd{\phantom{+}2.05}{0.55}
& \mstd{58.88}{3.51}
& \mstd{\phantom{+}0.14}{3.29} \\

&
& CDS~\citep{zhang2026cds}
& \mstd{73.70}{2.15}
& \mstd{$-$3.83}{3.85}
& \mstd{66.20}{2.17}
& \mstd{$-$3.13}{1.93}
& \mstd{72.47}{0.46}
& \mstd{$-$2.00}{0.81} \\

&
& RSIAT~\citep{zhao2026rsiat}
& \mstd{73.92}{2.70}
& \mstd{$-$3.92}{3.83}
& \mstd{66.28}{1.97}
& \mstd{$-$3.50}{1.93}
& \mstd{72.68}{0.92}
& \mstd{$-$2.18}{0.61} \\
\cmidrule(lr){2-9}

& Ours
& \textbf{TRACE}
& \mstd{\textbf{83.00}}{0.85}
& \mstd{\phantom{+}1.24}{0.91}
& \mstd{\textbf{75.32}}{1.43}
& \mstd{\phantom{+}1.79}{2.22}
& \mstd{\textbf{81.61}}{0.71}
& \mstd{\phantom{+}2.01}{1.26} \\
\midrule

\multirow{14}{*}{ECG-FM}
& \multirow{2}{*}{Naive}
& Joint Linear Probe
& \mstd{80.38}{2.19}
& ---
& \mstd{64.06}{3.40}
& ---
& \mstd{81.13}{0.79}
& --- \\

&
& Sequential Linear Probe
& \mstd{69.16}{2.65}
& \mstd{$-$7.59}{4.44}
& \mstd{67.85}{0.84}
& \mstd{$-$3.13}{2.99}
& \mstd{66.96}{1.92}
& \mstd{$-$5.89}{1.55} \\
\cmidrule(lr){2-9}

& \multirow{3}{*}{Prompt}
& L2P~\citep{wang2022l2p}
& \mstd{69.35}{2.55}
& \mstd{$-$7.07}{4.11}
& \mstd{67.99}{0.69}
& \mstd{$-$2.88}{3.45}
& \mstd{69.75}{1.60}
& \mstd{$-$3.46}{1.34} \\

&
& DualPrompt~\citep{wang2022dualprompt}
& \mstd{69.08}{2.52}
& \mstd{$-$8.28}{4.46}
& \mstd{67.69}{0.74}
& \mstd{$-$2.84}{3.11}
& \mstd{67.83}{1.74}
& \mstd{$-$4.91}{1.53} \\

&
& S-Prompt++~\citep{wang2022sprompts}
& \mstd{60.54}{1.48}
& \mstd{$-$5.68}{3.64}
& \mstd{60.62}{0.95}
& \mstd{$-$2.77}{5.24}
& \mstd{61.53}{2.66}
& \mstd{$-$5.62}{1.79} \\
\cmidrule(lr){2-9}

& \multirow{3}{*}{Statistics}
& SimpleCIL~\citep{zhou2023simplecil}
& \mstd{72.51}{1.05}
& \mstd{\phantom{+}7.52}{0.98}
& \mstd{71.58}{0.27}
& \mstd{\phantom{+}7.32}{1.83}
& \mstd{80.90}{0.33}
& \mstd{\phantom{+}12.81}{0.46} \\

&
& RanPAC~\citep{mcdonnell2023ranpac}
& \mstd{83.34}{1.70}
& \mstd{$-$4.06}{1.17}
& \mstd{82.20}{0.51}
& \mstd{$-$0.18}{1.55}
& \mstd{86.96}{1.33}
& \mstd{$-$0.97}{0.52} \\

&
& Fly-CL~\citep{zou2026flycl}
& \mstd{73.77}{0.34}
& \mstd{\phantom{+}1.47}{2.33}
& \mstd{70.48}{0.88}
& \mstd{$-$0.17}{0.57}
& \mstd{80.40}{0.54}
& \mstd{\phantom{+}1.37}{0.69} \\
\cmidrule(lr){2-9}

& \multirow{5}{*}{Other PEFT}
& MOS~\citep{sun2025mos}
& \mstd{66.00}{1.67}
& \mstd{$-$4.73}{3.87}
& \mstd{72.09}{2.27}
& \mstd{\phantom{+}4.29}{0.89}
& \mstd{75.19}{1.65}
& \mstd{\phantom{+}5.69}{1.90} \\

&
& CL-LoRA~\citep{he2025cllora}
& \mstd{73.83}{1.17}
& \mstd{\phantom{+}5.39}{1.64}
& \mstd{69.90}{3.37}
& \mstd{\phantom{+}5.85}{1.61}
& \mstd{74.93}{0.73}
& \mstd{\phantom{+}8.59}{0.22} \\

&
& TUNA~\citep{wang2025tuna}
& \mstd{70.71}{1.53}
& \mstd{$-$5.61}{2.75}
& \mstd{73.52}{1.25}
& \mstd{\phantom{+}3.89}{1.69}
& \mstd{74.05}{4.80}
& \mstd{\phantom{+}1.93}{4.41} \\

&
& CDS~\citep{zhang2026cds}
& \mstd{79.65}{2.41}
& \mstd{$-$7.90}{5.44}
& \mstd{81.09}{0.77}
& \mstd{$-$2.49}{2.50}
& \mstd{84.12}{0.85}
& \mstd{$-$3.79}{0.28} \\

&
& RSIAT~\citep{zhao2026rsiat}
& \mstd{79.26}{1.71}
& \mstd{$-$7.91}{5.63}
& \mstd{81.02}{0.68}
& \mstd{$-$2.67}{2.17}
& \mstd{84.89}{1.08}
& \mstd{$-$2.31}{0.43} \\
\cmidrule(lr){2-9}

& Ours
& \textbf{TRACE}
& \mstd{\textbf{85.69}}{0.14}
& \mstd{$-$1.42}{0.77}
& \mstd{\textbf{86.00}}{0.22}
& \mstd{\phantom{+}0.33}{1.84}
& \mstd{\textbf{90.70}}{0.43}
& \mstd{\phantom{+}0.66}{0.33} \\

\bottomrule
\end{tabular}
}
}
\caption{
Overall Macro-AUC and BWT-AUC performance comparison, reported as percentages (mean ~\textpm\ standard deviation).
}
\label{tab:overall_results_auc}
\end{table*}

\section{Experiments}

\begin{table}[t]
\centering

{\small
\setlength{\tabcolsep}{2.6pt}
\renewcommand{\arraystretch}{1.02}
\resizebox{\linewidth}{!}{
\begin{tabular}{lcccc}
\toprule
\textbf{Ablation Setting}
& \textbf{Macro-AUC}
& \textbf{BWT-AUC}
& \textbf{Macro-F1}
& \textbf{BWT-F1} \\
\midrule

\textbf{Full TRACE}
& \mstd{\textbf{83.00}}{0.85}
& \mstd{\textbf{\phantom{0}1.24}}{0.91}
& \mstd{\textbf{17.31}}{1.19}
& \mstd{\textbf{$-$11.72}}{3.25} \\

\hspace{0.6em}w/o CMP
& \mstd{82.13}{0.79}
& \mstd{\phantom{0}1.67}{0.79}
& \mstd{17.13}{0.56}
& \mstd{$-$10.97}{2.73} \\

\hspace{0.6em}w/o Shallow View
& \mstd{82.59}{0.99}
& \mstd{\phantom{0}0.47}{0.79}
& \mstd{16.70}{0.55}
& \mstd{$-$11.09}{3.22} \\

\hspace{0.6em}w/o LMM
& \mstd{80.25}{1.51}
& \mstd{\phantom{0}1.45}{1.16}
& \mstd{16.47}{0.65}
& \mstd{$-$10.45}{2.67} \\

\hspace{0.6em}w/o Rank-TBR + LOR
& \mstd{83.01}{0.85}
& \mstd{\phantom{0}1.25}{0.93}
& \mstd{12.03}{0.53}
& \mstd{\phantom{0}$-$9.62}{2.33} \\

\hspace{0.6em}w/o Rank-TBR
& \mstd{83.00}{0.85}
& \mstd{\phantom{0}1.24}{0.91}
& \mstd{17.30}{1.13}
& \mstd{$-$11.55}{2.84} \\

\hspace{0.6em}w/o LOR
& \mstd{82.99}{0.85}
& \mstd{\phantom{0}1.23}{0.92}
& \mstd{16.83}{0.77}
& \mstd{$-$11.60}{2.68} \\

\bottomrule
\end{tabular}
}
}

\caption{Ablation study on PTB-XL with HuBERT-ECG.}
\label{tab:ablation_hubert_ptbxl}
\end{table}

\begin{table}[t]
\centering

{\small
\setlength{\tabcolsep}{3.0pt}
\renewcommand{\arraystretch}{1.02}
\resizebox{\linewidth}{!}{
\begin{tabular}{
    l
    c
    c
    c
}
\toprule
\multirow{2}{*}{\textbf{Representation}}
& \textbf{Overall AUC}
& \textbf{Hard AUC}
& \textbf{Minority AUC} \\
& $(\%,\uparrow)$
& $(\%,\uparrow)$
& $(\%,\uparrow)$ \\
\midrule

Foundation Anchor
& \mstd{77.72}{1.37}
& \mstd{70.50}{3.52}
& \mstd{73.95}{9.12} \\

\hspace{0.6em}w/ CMP
& \mstd{79.41}{1.44}
& \mstd{72.68}{2.74}
& \mstd{77.04}{9.45} \\

\hspace{0.6em}w/ Shallow View
& \mstd{79.10}{1.52}
& \mstd{71.01}{2.38}
& \mstd{73.11}{6.16} \\

\hspace{0.6em}w/ LMM
& \mstd{81.60}{0.90}
& \mstd{77.52}{3.25}
& \mstd{77.37}{7.86} \\

\hspace{0.6em}w/ CMP + Shallow View
& \mstd{80.25}{1.51}
& \mstd{72.11}{2.54}
& \mstd{75.70}{6.33} \\

\hspace{0.6em}w/ CMP + LMM
& \mstd{82.59}{0.99}
& \mstd{78.69}{2.93}
& \mstd{79.59}{7.51} \\

\hspace{0.6em}w/ Shallow View + LMM
& \mstd{82.13}{0.79}
& \mstd{77.00}{0.47}
& \mstd{77.47}{5.39} \\

\textbf{Full FMSE}
& \mstd{\textbf{83.00}}{0.85}
& \mstd{\textbf{78.00}}{0.18}
& \mstd{\textbf{79.89}}{5.34} \\

\bottomrule
\end{tabular}
}
}

\caption{FMSE analysis on PTB-XL with HuBERT-ECG.}
\label{tab:fmse_mechanism}
\end{table}

\subsection{Experimental Setups}

\paragraph{Benchmarks and backbones.}
We conduct experiments on three multi-label ECG datasets:
PTB-XL~\citep{wagner_ptb-xl_2020},
Georgia~\citep{perez2021physionet2020}, and
ECG-Arrhythmia~\citep{zheng2022ecgarrhythmia}.
For PTB-XL, we use the diagnostic subclass label space with 23 subclasses.
The main benchmark comparisons are conducted over \textbf{10 random label orders}.
We evaluate CL on two ECG foundation models,
HuBERT-ECG~\citep{coppola2024hubertecg} and ECG-FM~\citep{mckeen2025ecgfm}, following the original data preprocessing protocols established for the two ECG foundation models.

\paragraph{Baselines and metrics.} We compare \textsc{TRACE} with joint and sequential linear probing, prompt-based methods including \textbf{L2P}~\citep{wang2022l2p}, \textbf{DualPrompt}~\citep{wang2022dualprompt}, and \textbf{S-Prompt++}~\citep{wang2022sprompts}, statistics-based methods including \textbf{SimpleCIL}~\citep{zhou2023simplecil}, \textbf{RanPAC}~\citep{mcdonnell2023ranpac}, and \textbf{Fly-CL}~\citep{zou2026flycl}, and other PEFT-based CL methods including \textbf{MOS}~\citep{sun2025mos}, \textbf{CL-LoRA}~\citep{he2025cllora}, \textbf{TUNA}~\citep{wang2025tuna}, \textbf{CDS}~\citep{zhang2026cds}, and \textbf{RSIAT}~\citep{zhao2026rsiat}. All baselines in Table~\ref{tab:overall_results_auc} use the original backbone representations without FMSE. We report final \textbf{Macro-AUC}, \textbf{Macro-F1}, and the associated backward transfer metrics (\textbf{BWT-AUC}, \textbf{BWT-F1}; Appendix F).

\subsection{Experimental Results}

\paragraph{Overall performance.}
Table~\ref{tab:overall_results_auc} reports the final Macro-AUC across three ECG benchmarks and two pretrained ECG backbones. TRACE achieves the best performance in all six backbone-dataset combinations. Among existing CL baselines, RanPAC is the strongest overall, suggesting that frozen analytic statistics provide a useful replay-free anchor, whereas prompt-based and sequential PEFT methods are less effective under fine-grained multi-label ECG streams. Compared with RanPAC, TRACE improves Macro-AUC by $8.28$, $6.09$, and $7.25$ points on HuBERT-ECG, and by $2.35$, $3.80$, and $3.74$ points on ECG-FM for PTB-XL, Georgia, and ECG-Arrhythmia, respectively. It also improves BWT-AUC on most settings and achieves positive BWT-AUC on all HuBERT-ECG datasets and two ECG-FM datasets. These results support our main observation that boundary stability is useful but insufficient: enriching the fixed representation with ECG-prior evidence further improves fine-grained discrimination while preserving analytic compatibility. The supplementary material further evaluates multi-label decision quality after thresholding. On ECG-FM, TRACE improves Macro-F1 over RanPAC by $6.95$, $5.71$, and $7.19$ points on the three datasets, showing that the improved analytic scores can be effectively converted into more reliable multi-label diagnostic decisions.

\paragraph{Ablation study.}
Table~\ref{tab:ablation_hubert_ptbxl} validates the contribution of each TRACE component. Removing LMM causes the largest Macro-AUC drop, from $83.00\%$ to $80.25\%$, confirming the importance of lead-resolved multiscale morphology. Removing CMP or the shallow foundation view also reduces Macro-AUC to $82.13\%$ and $82.59\%$, respectively, showing that clinical morphology, intermediate foundation context, and multiscale waveform priors provide complementary diagnostic evidence. The readout ablation separates representation learning from decision calibration. FMSE with the raw analytic readout preserves strong ranking performance ($83.01\%$ AUC), but yields poor binary decisions ($12.03\%$ F1). %Rank-TBR and LOR close this score-to-decision gap at different stages: Rank-TBR corrects label-dependent score offsets while preserving within-label ranking, and LOR refines label-wise operating points for multi-label prediction. Removing either stage alone causes limited degradation because the two calibrations partially compensate for each other, whereas removing both substantially reduces F1. This confirms that Rank-TBR and LOR jointly convert stable analytic rankings into reliable multi-label decisions under continual diagnostic scenarios.
Rank-TBR independently provides a rank-preserving default operating point, whereas LOR derives final thresholds from accumulated statistics and validation feedback. Under LOR, the Rank-TBR displacement cancels with the corresponding score-mean shift, explaining why removing Rank-TBR alone has negligible effect. Removing both adjustments substantially reduces F1 while leaving AUC nearly unchanged; the more negative BWT-F1 of full TRACE does not indicate improved retention.

\paragraph{Complementary diagnostic evidence in FMSE.}
Table~\ref{tab:fmse_mechanism} verifies that the three FMSE views contribute complementary evidence beyond the foundation anchor. CMP improves minority-diagnosis AUC, showing that fixed clinical measurements provide stable global physiological cues for underrepresented labels. The shallow foundation view recovers intermediate contextual and waveform information before deep aggregation. LMM brings the largest single-view gains on overall, hard, and minority subsets, confirming the importance of localized lead-resolved multiscale morphology. Combining all three views achieves the best overall and minority AUC and remains close to the best hard-diagnosis performance, indicating that FMSE improves ECG representations through complementary physiological evidence rather than a single dominant feature source.

\begin{figure}[t]
    \centering
    \includegraphics[width=0.95\columnwidth]{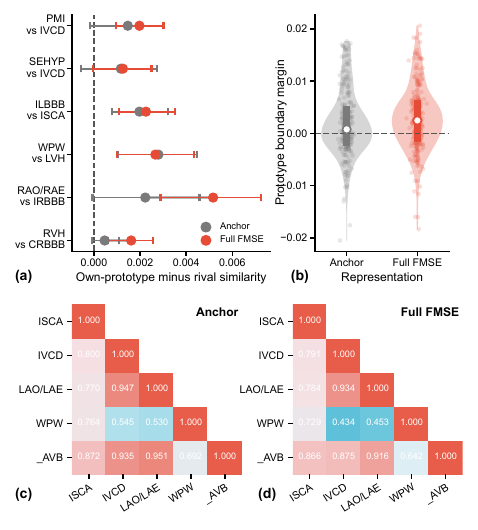}
    \caption{
    Representation geometry of difficult ECG diagnoses.
    (a) Prototype boundary margins for representative minority diagnoses against their fixed strongest competitors.
    (b) Class-balanced distribution of sample-level margins.
    (c,d) Centered-prototype cosine similarity among predefined hard diagnoses under the Foundation Anchor and Full FMSE.
    }
    \label{fig:trace_geometry}
\end{figure}

\paragraph{Representation of hard and minority diagnoses.}
We further verify whether FMSE improves the geometry of difficult ECG labels. For minority diagnoses, we measure the prototype boundary margin against the strongest competing class identified in the foundation-anchor space:
\[
m_c(x)=\cos(z(x),\mu_c)-\cos(z(x),\mu_{r(c)}),
\]
computed on samples with $y_c=1$ and $y_{r(c)}=0$. This margin measures whether samples of diagnosis $c$ are closer to their own prototype than to the most competitive rival. As shown in Fig.~\ref{fig:trace_geometry}(a,b), Full FMSE increases the average margin for most displayed minority diagnoses and shifts the class-balanced margin distribution toward positive values, indicating stronger separation of minority diagnoses from their competing labels.

For hard diagnoses, we remove the global prototype mean and compute centered-prototype similarity,
\[
S_{cd}=\cos(\mu_c-\bar{\mu},\mu_d-\bar{\mu}),
\]
which focuses on class-specific overlap after suppressing shared rhythm and waveform components. Fig.~\ref{fig:trace_geometry}(c,d) shows that centered similarity decreases for nine of the ten displayed hard-diagnosis pairs, with the mean dropping from $0.7806$ to $0.7424$. These results show that FMSE does not merely expand feature dimensionality. It strengthens minority-label separation and reduces residual overlap among fine-grained hard diagnoses under realistic ECG CL settings.

\section{Conclusion}
In this work, we study replay-free multi-label CL for pretrained ECG foundation models, motivated by the evolving use of ECG in clinical diagnosis and daily monitoring. We show that ECG differs from classical vision-oriented CL, as ECG labels are highly overlapping, waveform-dependent, and shaped by subtle physiological variations. We propose an innovative approach to enrich frozen ECG foundation representations with task-invariant physiological priors and calibrate analytic predictions for imbalanced multi-label diagnosis while preserving a shared representation space. Our results suggest a practical route for extending ECG foundation models over time: stable pretrained representations can be complemented with clinical and multiscale waveform evidence to handle new diagnostic labels, changing populations, and diverse acquisition conditions. This may help build ECG models that remain stable and physiologically grounded as cardiac data accumulate across both healthcare and everyday monitoring scenarios with continuous real-world deployment.
\paragraph{Limitations and Future Work.}
Although TRACE addresses replay-free multi-label CL for ECG foundation models, several extensions remain open. First, our experiments construct CL from existing ECG datasets. Future work should validate TRACE in prospective clinical deployment, where populations, devices, and diagnostic demands evolve over time. Second, TRACE uses ECG-specific knowledge for representation augmentation. Future work can learn scalable priors from clinical data and multimodal patient records.

\section*{Acknowledgments}
This work was supported in part by Beijing Nova Program under Grant 202604841279, in part by the National Natural Science Foundation of China under Grant T2622023 and Grant 62406160, in part by China Postdoctoral Science Foundation under Grant 2025M781489, and in part by its Postdoctoral Fellowship Program under Grant GZC20260911. 
% Additional support was provided under Grant No.~\texttt{XXXXXX}.

%\clearpage

\bibliography{main}

\clearpage

\appendix
\section*{Supplementary Material}

\section{Appendix A: Additional Related Work}
\label{sec:related_work}

\paragraph{CL with Pretrained Models.}
CL has recently shifted from training task-specific models from scratch to adapting pretrained foundation models across sequential downstream tasks~\citep{zhou2024ptmclsurvey,mcdonnell2023ranpac,wang2025hide,yan2026flyprompt,sun2026mepopp}. Existing methods mainly fall into two groups. Parameter-efficient fine-tuning (PEFT)-based methods (e.g., prompt, prefix, LoRA and adapter) update a small set of task- or context-specific parameters while keeping most pretrained weights frozen~\citep{wistuba2024peftcl,liang2024inflora,wang2022l2p,wang2022dualprompt}. Statistics- and analytic-learning-based methods instead rely on prototypes, accumulated statistics, or closed-form classifier updates to preserve previous knowledge in a relatively stable representation space~\citep{zhuang2022acil,mcdonnell2023ranpac,zhang2023slca}. In this direction, TS-ACL extends closed-form learning to time-series CL~\citep{li2024tsacl}, while REAL enhances analytic representations using feature fusion and distillation~\citep{he2026real}. Pretrained CL methods have also achieved strong results on vision and vision-oriented multimodal benchmarks~\citep{zhou2026brima,yan2026ce4l}, where pretrained representations often provide relatively stable category structures. However, their behavior in non-visual foundation models remains less clear, as different modalities may exhibit distinct representation geometry, label semantics, and forgetting patterns. For example, pretrained audio CL has shown anti-forgetting behaviors different from pretrained image CL~\citep{li2026pace}. This motivates a closer study of CL in ECG foundation models.

\paragraph{Multi-Label Continual Learning.}
Multi-label CL introduces additional challenges because each instance may be associated with multiple correlated labels, while label availability and class frequencies can vary across incremental stages. Existing studies have mainly addressed missing historical labels, class imbalance, and label dependencies. Early methods model cross-task label correlations through augmented graph structures or restore historical knowledge under partial-label supervision~\citep{du2024agcn,dong2023krt}. Recent methods further address positive--negative imbalance through label- and loss-level rebalancing or optimize imbalance-sensitive metrics such as Macro-AUC~\citep{du2025rebll,zhang2025macroauc}. In particular, L3A extends exemplar-free analytic learning to multi-label CIL by combining pseudo-label augmentation for missing historical labels with a sample-weighted analytic classifier~\citep{zhang2025l3a}. Multi-label CL has also been investigated in medical applications. For example, CARL-CXR freezes a chest-radiograph backbone and uses task-specific adapters, classifier heads, latent task routing, and feature-level replay for task-unknown inference~\citep{kavitha2026carlcxr}. However, existing methods are primarily developed on visual benchmarks or rely on replay, task-specific components, or historical-label reconstruction. How to support replay-free multi-label learning in a shared diagnostic space remains less explored, particularly for highly similar, imbalanced labels with heterogeneous decision thresholds.

\paragraph{ECG Foundation Models.}
ECG diagnosis differs from object-centric recognition because diagnostic labels correspond to cardiac functional states reflected in waveform morphology, rhythm patterns, temporal dependencies, and multi-label clinical structures~\citep{tian2024ked}. Recent ECG foundation models show that large-scale pretraining can learn transferable cardiac representations for diverse downstream tasks~\citep{mckeen2025ecgfm,li2025ecgfounder,coppola2024hubertecg,sharma2025ecgnestfm}. In parallel, several studies have explored continual ECG diagnosis under sequential disease, multi-center adaptation, or domain-shift scenarios~\citep{kiyasseh_clinical_2021,gao2023ecgcl,kim2024multicentercl,feng2025cibl,dreamcl2025}. Yet these two lines remain largely disconnected: most ECG-specific CL studies do not build on modern ECG foundation models, whereas ECG foundation models are usually evaluated under static fine-tuning or transfer settings. It therefore remains unclear how pretrained ECG representations should be continually adapted when diagnostic labels are highly similar, multi-label, imbalanced, and dependent on fine-grained waveform evidence. Related physiological signals pose a similar challenge. For example, EEG representations vary across trials, subjects, and learning stages. This variability makes fixed semantic anchors unreliable in both cross-subject transfer and continual adaptation settings~\citep{zhou2026proca}.
\section{Appendix B: Detailed Method and Derivations}
\label{app:method}

This appendix provides the implementation details of \textsc{TRACE}.
All feature extractors and projections in FMSE are frozen. At session
$t$, the learner observes only the labels in
$\mathcal{Y}_{\leq t}$; unrevealed labels are excluded when accumulating analytic statistics and estimating operating points.

\subsection{Overview of TRACE}
\label{app:overview}

Given a 12-lead ECG record $x$, TRACE first constructs a frozen
multi-view representation $\Phi(x;\alpha)$ through FMSE. It then
updates label-wise analytic statistics for revealed labels. Rank-TBR
provides a statistics-derived default decision adjustment, whereas
LOR determines the final multi-label decisions. The resulting prediction pipeline is summarized as:
\begin{equation}
 x
 \longrightarrow
 \Phi(x;\alpha)
 \longrightarrow
 \{s_{t,c}^{\mathrm{rank}}(x)\}_{c\in\mathcal{Y}_{\leq t}}
 \longrightarrow
 \{\widehat y_{t,c}(x)\}_{c\in\mathcal{Y}_{\leq t}}.
 \label{eq:trace_overview}
\end{equation}

FMSE contains a stable foundation anchor, a clinical morphology prior,
a shallow frozen foundation view, and a lead-resolved multiscale
morphology view. Let $\operatorname{Norm}(\cdot)$ denote $\ell_2$
normalization. The final feature is
\begin{equation}
\begin{aligned}
 \Phi(x;\alpha)
 =
 \operatorname{Norm}\Big(
 [&z_{\mathrm{de}}(x);
   z_{\mathrm{clin}}(x); \\
  &\alpha z_{\mathrm{sh}}(x);
   \alpha z_{\mathrm{ms}}(x)]
 \Big),
\end{aligned}
\label{eq:fmse_joint_appendix}
\end{equation}
where $\alpha$ is fixed throughout the task stream. Let $d_{\mathrm{de}}$, $d_{\mathrm{clin}}$, $d_{\mathrm{sh}}$, and $d_{\mathrm{ms}}$ denote the capacity-selected output dimensions of the four views. Then $\Phi(x;\alpha)\in\mathbb{R}^{d_\Phi}$, with $d_\Phi=d_{\mathrm{de}}+d_{\mathrm{clin}}+d_{\mathrm{sh}}+d_{\mathrm{ms}}$. Appendix J reports the corresponding feature dimensions for each PTM--dataset combination.

\begin{algorithm}[!t]
\caption{TRACE at session $t$.}
\label{alg:trace}
\small
\begin{algorithmic}[1]
\Require Current session $\mathcal{D}_t$; revealed labels
$\mathcal{C}_t$; previous sufficient statistics
\Ensure Updated analytic readout, Rank-TBR default shift, and LOR thresholds

\ForAll{mini-batches $(x,y)$ in $\mathcal{D}_t$}
    \State Compute $\Phi(x;\alpha)$ using frozen FMSE
    \State Select $y_{\mathcal{C}_t}$ before statistic update
    \ForAll{$c\in\mathcal{C}_t$}
        \State Update $G_{t,c}$, $q^{\mathrm{raw}}_{t,c}$,
        $h_{t,c}$, $n_{t,c}$, and $n^+_{t,c}$
    \EndFor
\EndFor

\ForAll{$c\in\mathcal{C}_t$}
    \State Solve $w^{\mathrm{raw}}_{t,c}$ using
    Eq.~\eqref{eq:raw_analytic_readout}
    \State Construct $q^{\mathrm{bal}}_{t,c}$ and
    $w^{\mathrm{bal}}_{t,c}$ using
    Eq.~\eqref{eq:balanced_analytic_reference}
    \State Compute $\delta^{\mathrm{TBR}}_{t,c}$ using
    Eq.~\eqref{eq:rank_tbr_score}
    \State Compute $\theta^{\mathrm{base}}_{t,c}$ using
    Eq.~\eqref{eq:lor_base_threshold}
\EndFor

\State Select $\Delta^{\mathrm{LOR}}_t$ on the current validation split
\ForAll{$c\in\mathcal{C}_t$}
    \State Set
    $\theta^{\mathrm{LOR}}_{t,c}
    \gets
    \theta^{\mathrm{base}}_{t,c}
    +
    \Delta^{\mathrm{LOR}}_t$
\EndFor
\end{algorithmic}
\end{algorithm}

\subsection{Frozen Multi-Scale Expansion}
\label{app:fmse}

\subsubsection{Foundation Anchor and Shallow Foundation View}

Let $H^{(0)}(x)$ denote the pre-encoder positional sequence of the frozen
PTM. For HuBERT-ECG, this sequence follows convolutional feature
extraction, projection, and positional embedding; for ECG-FM, it follows
the pretrained feature and positional processing. The Foundation Anchor pools this sequence and applies a fixed,
backbone-specific projection:
\begin{equation}
 z_{\mathrm{de}}(x)
 =
 \operatorname{Norm}\!\left(
 \rho_{\mathrm{de}}^{\mathrm{PTM}}
 \left(
 \operatorname{Mean}_{\tau}[H^{(0)}(x)]
 \right)
 \right).
\label{eq:foundation_anchor}
\end{equation}
For HuBERT-ECG, $\rho_{\mathrm{de}}^{\mathrm{PTM}}$ is a
signed-dual projection; ECG-FM uses its configured fixed projection.
For $u\in\mathbb{R}^{d}$ and a fixed random matrix
$P\in\mathbb{R}^{d\times m}$, the signed-dual projection is
\begin{equation}
 \operatorname{SDP}_{P}(u)
 =
 \left[
 \operatorname{ReLU}(uP);
 \operatorname{ReLU}(-uP)
 \right].
\label{eq:signed_dual_projection}
\end{equation}
For HuBERT-ECG, the concatenated halves form the configured anchor
(512 dimensions at capacity 1.0), preserving the positive and negative responses of the fixed projection without introducing any trainable parameters.

To retain shallow contextual information, the first two frozen
transformer blocks are applied to $H^{(0)}(x)$:
\begin{equation}
 H^{(2)}(x)
 =
 \operatorname{Enc}_{2}\!\left(
 \operatorname{Enc}_{1}(H^{(0)}(x))
 \right).
\label{eq:shallow_hidden}
\end{equation}
The Shallow Foundation View is
\begin{equation}
 z_{\mathrm{sh}}(x)
 =
 \operatorname{Norm}\!\left(
 \operatorname{Mean}_{\tau}[H^{(2)}(x)]
 P_{\mathrm{sh}}
 \right),
\label{eq:shallow_view}
\end{equation}
where $P_{\mathrm{sh}}$ is fixed with output dimension $d_{\mathrm{sh}}$.
For ECG-FM, the shallow view uses the first two frozen Fairseq encoder
layers. Both views remain frozen throughout CL.

\subsubsection{Clinical Morphology Prior}

CMP extracts a deterministic clinical descriptor
$p(x)\in\mathbb{R}^{d_{\mathrm{clin,in}}}$ directly from the ECG. It
contains lead-wise global waveform statistics, rhythm and interval
measurements, median-beat QRS and ST--T morphology, inter-lead and
axis relations, and extraction-quality indicators. Missing or
unreliable measurements are assigned zero after masking. Let
$\widetilde p(x)$ denote the masked and normalized descriptor. CMP is
then computed as
\begin{equation}
 z_{\mathrm{clin}}(x)
 =
 \operatorname{Norm}\!\left(
 \widetilde p(x)P_{\mathrm{clin}}
 \right),
\label{eq:cmp_projection}
\end{equation}
where $P_{\mathrm{clin}}\in
\mathbb{R}^{d_{\mathrm{clin,in}}\times d_{\mathrm{clin}}}$ is fixed after initialization.
Thus, CMP contributes low-cost clinical morphology evidence without updating the parameters of the foundation model.

\subsubsection{Lead-resolved Multiscale Modulus}

LMM retains lead-specific local morphology that can be compressed by
global pooling. For each lead $\ell$ and scale $r$, a fixed
zero-mean two-sided kernel $k_r$ is applied to the standardized lead
signal $x_\ell$:
\begin{equation}
 m_{\ell,r}(x)
 =
 \left|
 x_\ell * k_r
 \right|,
 \qquad
 r\in\{7,15,31,63\}.
\label{eq:lmm_modulus}
\end{equation}
The four odd kernel lengths correspond to fixed short-to-long temporal
scales at the input sampling rate. Each modulus response is summarized
by four adaptive temporal bins, its temporal mean, and its temporal
standard deviation:
\begin{equation}
 d_{\ell,r}(x)
 =
 \left[
 \operatorname{Pool}_{4}(m_{\ell,r});
 \operatorname{Mean}(m_{\ell,r});
 \operatorname{Std}(m_{\ell,r})
 \right].
\label{eq:lmm_statistics}
\end{equation}
The complete LMM descriptor has
$12\times4\times(4+2)=288$ entries:
\begin{equation}
 z_{\mathrm{ms}}(x)
 =
 \operatorname{Norm}\!\left(
 \left[
 d_{\ell,r}(x)
 \right]_{\ell,r}
 P_{\mathrm{ms}}
 \right),
\label{eq:lmm_projection}
\end{equation}
where $P_{\mathrm{ms}}\in\mathbb{R}^{288\times d_{\mathrm{ms}}}$ is fixed.
Accordingly, LMM adds no trainable parameters while preserving localized and lead-resolved waveform evidence across temporal scales.

\subsubsection{Feature Fusion}

Before concatenation, every branch is independently $\ell_2$
normalized. The shallow and LMM views are multiplied by the fixed
weight $\alpha$, whereas the Foundation Anchor and CMP remain at unit
weight. A final $\ell_2$ normalization produces Eq.~\eqref{eq:fmse_joint_appendix}.
This prevents the analytic Gram statistic from being dominated by a high-dimensional branch solely through the scale of its features.

\subsection{Rank-Preserving Target-Balanced Regression}
\label{app:rank_tbr}

Let $\mathcal{C}_t=\mathcal{Y}_{\leq t}$ be the revealed label set at
session $t$, $Z_t\in\mathbb{R}^{N_t\times d}$ the FMSE feature matrix,
and $y_{t,c}\in\{0,1\}^{N_t}$ the observed target vector for
$c\in\mathcal{C}_t$. TRACE maintains a separate statistic set for each
label. For every $c\in\mathcal{C}_t$, we update
\begin{equation}
\begin{aligned}
 G_{t,c} &= G_{t-1,c}+Z_t^\top Z_t, \\
 q^{\mathrm{raw}}_{t,c}
 &= q^{\mathrm{raw}}_{t-1,c}+Z_t^\top y_{t,c}, \\
 h_{t,c} &= h_{t-1,c}+Z_t^\top\mathbf{1}, \\
 n_{t,c} &= n_{t-1,c}+N_t, \qquad
 n^+_{t,c}=n^+_{t-1,c}+\mathbf{1}^\top y_{t,c}.
\end{aligned}
\label{eq:strict_label_statistics}
\end{equation}
For $c\notin\mathcal{C}_t$, all corresponding statistics remain
unchanged. Hence, an unrevealed label neither receives a target
column nor treats future positive labels as negatives.

The raw label-wise analytic readout is
\begin{equation}
\begin{aligned}
 w^{\mathrm{raw}}_{t,c}
 &=
 \left(G_{t,c}+\lambda I\right)^{-1}q^{\mathrm{raw}}_{t,c},\\
 s^{\mathrm{raw}}_{t,c}(x)
 &=
 \Phi(x;\alpha)^\top w^{\mathrm{raw}}_{t,c}.
\end{aligned}
\label{eq:raw_analytic_readout}
\end{equation}
Here, $\lambda$ is the ridge coefficient. Let
$\pi_{t,c}=n^+_{t,c}/n_{t,c}$ be the revealed-label prevalence. The
positive and negative balancing factors are
\begin{equation}
 \omega^+_{t,c}
 =
 \left(
 \frac{1-\pi_{t,c}}{\pi_{t,c}}
 \right)^{\gamma/2},
\qquad
 \omega^-_{t,c}
 =
 \left(
 \frac{\pi_{t,c}}{1-\pi_{t,c}}
 \right)^{\gamma/2}.
\label{eq:tbr_weights}
\end{equation}
The balanced analytic reference is obtained by
\begin{equation}
\begin{aligned}
 q^{\mathrm{bal}}_{t,c}
 &=
 \operatorname{Clip}_{\kappa r_{t,c}}
 \left(
 \omega^+_{t,c}q^{\mathrm{raw}}_{t,c}
 -
 \omega^-_{t,c}
 \left[h_{t,c}-q^{\mathrm{raw}}_{t,c}\right]
 \right), \\
 w^{\mathrm{bal}}_{t,c}
 &=
 \left(
 G_{t,c}+\lambda I
 \right)^{-1}
 q^{\mathrm{bal}}_{t,c},
\end{aligned}
\label{eq:balanced_analytic_reference}
\end{equation}
where $r_{t,c}$ is the mean absolute entry of $h_{t,c}$ and
$\operatorname{Clip}_{\kappa r_{t,c}}$ denotes component-wise clipping
to $[-\kappa r_{t,c},\kappa r_{t,c}]$.

Rather than replacing the raw readout with the balanced solution,
Rank-TBR transfers only its label-wise decision displacement. This
uses imbalance information without changing the raw analytic direction.
Specifically, we fit
\begin{equation}
 s^{\mathrm{bal}}_{t,c}(x)
 \approx
 a_{t,c}s^{\mathrm{raw}}_{t,c}(x)+b_{t,c},
\qquad
 a_{t,c}>0,
\label{eq:tbr_affine}
\end{equation}
using the first- and second-order sufficient statistics in
Eq.~\eqref{eq:strict_label_statistics}. Equivalently,
\begin{equation}
\begin{aligned}
 a_{t,c}
 &=
 \frac{
 \operatorname{Cov}_{t,c}
 \left(
 s^{\mathrm{raw}}_{t,c},
 s^{\mathrm{bal}}_{t,c}
 \right)
 }{
 \operatorname{Var}_{t,c}
 \left(
 s^{\mathrm{raw}}_{t,c}
 \right)
 }, \\
 b_{t,c}
 &=
 \mathbb{E}_{t,c}
 \left[
 s^{\mathrm{bal}}_{t,c}
 \right]
 -
 a_{t,c}\mathbb{E}_{t,c}
 \left[
 s^{\mathrm{raw}}_{t,c}
 \right].
\end{aligned}
\label{eq:tbr_closed_form}
\end{equation}
A numerically invalid or non-positive slope falls back to
$a_{t,c}=1$ and $b_{t,c}=0$. The deployed Rank-TBR score is
\begin{equation}
\begin{aligned}
 \delta^{\mathrm{TBR}}_{t,c}
 &=
 \frac{b_{t,c}}{a_{t,c}}, \\
 s^{\mathrm{rank}}_{t,c}(x)
 &=
 s^{\mathrm{raw}}_{t,c}(x)
 +
 \delta^{\mathrm{TBR}}_{t,c}.
\end{aligned}
\label{eq:rank_tbr_score}
\end{equation}
Because $\delta^{\mathrm{TBR}}_{t,c}$ is constant for label $c$, Rank-TBR preserves the within-label ordering of the raw analytic solution. Used independently, it supplies a default decision adjustment without searching thresholds in each session.

\subsection{Label-wise Operating-point Refinement}
\label{app:lor}

Rank-TBR provides a default operating-point adjustment, but ECG
labels differ in prevalence and score distributions. Furthermore,
current-session validation may lack positive or negative examples for
many revealed labels. LOR therefore constructs label-wise statistical
base thresholds and searches only one session-shared validation offset.
For each revealed label, the score mean and standard deviation are
computed from the same reveal-time sufficient statistics:
\begin{equation}
\begin{aligned}
 \mu_{t,c}
 &=
 \frac{
 h_{t,c}^{\top}w^{\mathrm{raw}}_{t,c}
 }{
 n_{t,c}
 }
 +
 \delta^{\mathrm{TBR}}_{t,c}, \\
 \sigma_{t,c}
 &=
 \left[
 \frac{
 (w^{\mathrm{raw}}_{t,c})^\top
 G_{t,c}w^{\mathrm{raw}}_{t,c}
 }{
 n_{t,c}
 }
 -
 \left(
 \frac{
 h_{t,c}^{\top}w^{\mathrm{raw}}_{t,c}
 }{
 n_{t,c}
 }
 \right)^2
 \right]^{1/2}.
\end{aligned}
\label{eq:lor_score_moments}
\end{equation}
Under a Gaussian score approximation, the prevalence-aware base
threshold is
\begin{equation}
 \theta^{\mathrm{base}}_{t,c}
 =
 \mu_{t,c}
 +
 F_{\mathcal{N}}^{-1}
 \left(
 1-\pi_{t,c}
 \right)
 \sigma_{t,c},
\label{eq:lor_base_threshold}
\end{equation}
where $F_{\mathcal{N}}^{-1}$ is the inverse standard-normal CDF.

LOR further selects one session-shared residual offset on the current
validation split:
\begin{equation}
\begin{aligned}
 \Delta^{\mathrm{LOR}}_t
 &=
 \arg\max_{\Delta\in\mathcal{D}}
 \operatorname{MacroF1}(\mathcal{P}_{\Delta}),\\
 \mathcal{P}_{\Delta}
 &=
 \left\{
 \mathbb{I}\!\left[
 s^{\mathrm{rank}}_{t,c}(x)
 >
 \theta^{\mathrm{base}}_{t,c}+\Delta
 \right]
 \right\}_{c\in\mathcal{C}_t}.
\end{aligned}
\label{eq:lor_delta}
\end{equation}
where $\mathcal{D}$ is a fixed one-dimensional grid. Only target
entries of labels in $\mathcal{C}_t$ are used in this objective. The
final decision is
\begin{equation}
 \theta^{\mathrm{LOR}}_{t,c}
 =
 \theta^{\mathrm{base}}_{t,c}
 +
 \Delta^{\mathrm{LOR}}_t ,
\label{eq:lor_threshold}
\end{equation}
\begin{equation}
 \widehat y_{t,c}(x)
 =
 \mathbb{I}
 \left[
 s^{\mathrm{rank}}_{t,c}(x)
 >
 \theta^{\mathrm{LOR}}_{t,c}
 \right],
\qquad
 c\in\mathcal{C}_t.
\label{eq:lor_prediction}
\end{equation}
Rank-TBR and LOR address distinct operating-point requirements. Rank-TBR provides a rank-preserving, imbalance-aware default decision rule without per-session threshold search. LOR estimates label-specific thresholds from accumulated prevalence and score moments and uses a session-shared validation adjustment for final multi-label decisions.

\begin{table}[t]
\centering
\caption{Main notation used in TRACE.}
\label{tab:trace_notation}
\renewcommand{\arraystretch}{1.05}
\setlength{\tabcolsep}{3.0pt}
\begin{tabular}{p{0.19\columnwidth}p{0.73\columnwidth}}
\toprule
\textbf{Symbol} & \textbf{Definition} \\
\midrule
$x$ & A 12-lead ECG record. \\
$t$ & Continual-learning session index. \\
$\mathcal{C}_t$ & Revealed label set at session $t$. \\
$\Phi(x;\alpha)$ & $d_\Phi$-dimensional, capacity-selected FMSE feature. \\
$Z_t$ & FMSE feature matrix of the current session. \\
$G_{t,c}$ & Reveal-time feature Gram statistic for label $c$. \\
$q^{\mathrm{raw}}_{t,c}$ & Raw feature--target cross statistic. \\
$h_{t,c}$ & Cumulative feature sum for label $c$. \\
$n_{t,c},n^+_{t,c}$ & Observed and positive counts for label $c$. \\
$\pi_{t,c}$ & Reveal-time prevalence $n^+_{t,c}/n_{t,c}$. \\
$w^{\mathrm{raw}}_{t,c}$ & Raw ridge readout for label $c$. \\
$w^{\mathrm{bal}}_{t,c}$ & Balanced analytic reference readout. \\
$\delta^{\mathrm{TBR}}_{t,c}$ & Label-wise Rank-TBR score displacement. \\
$\Delta^{\mathrm{LOR}}_t$ & Session-shared LOR operating-point offset. \\
$\theta^{\mathrm{LOR}}_{t,c}$ & Final decision threshold for label $c$. \\
\bottomrule
\end{tabular}
\end{table}
\section{Appendix C: Dataset and Continual-Learning Protocol}
\label{app:dataset_protocol}

This appendix specifies the data streams and information constraints used in
all experiments.  Appendix D details backbone selection, PTM-specific preprocessing, and implementation.

\subsection{Datasets and Experimental Cohorts}

We use three public 12-lead ECG sources.  PTB-XL is the primary benchmark
because it provides expert multi-label annotations and predefined stratified
folds~\citep{wagner_ptb-xl_2020}.  Georgia is an independent 12-lead source from
the PhysioNet/Computing in Cardiology Challenge 2020 collection, and
ECG-Arrhythmia is a larger public 12-lead collection with rhythm and
cardiovascular-condition labels~\citep{perez2021physionet2020,zheng2022ecgarrhythmia}.
The three sources preserve the clinical modality while differing in cohort,
scale, and released label space.  They therefore assess robustness beyond a
single benchmark without treating an unmeasured source difference as a formal
domain-shift quantity.

Table~\ref{tab:protocol_cohorts} reports the post-mapping experimental cohorts,
not the unfiltered counts on dataset landing pages.  For PTB-XL, records with
no mapped diagnostic subclass are excluded.  The ECG-FM target rule further
retains mapped SCP codes only when their recorded likelihood is at least 50;
this changes the number of learner-eligible records but not the 23-label
vocabulary.  Georgia and ECG-Arrhythmia use their released versioned split
files without an additional label remapping.

\begin{table*}[t]
\centering
\caption{Experimental cohorts and fixed streams.  ``Eligible'' denotes records
with at least one target available to the corresponding learner.}
\label{tab:protocol_cohorts}
\renewcommand{\arraystretch}{1.05}
\setlength{\tabcolsep}{3.4pt}
\small
\begin{tabular}{lccccc}
\toprule
\textbf{Stream} & \textbf{Records (train / val / test)} & \textbf{Eligible} & \textbf{Labels} & \textbf{Sessions/order} & \textbf{Source / loader Hz} \\
\midrule
PTB-XL, HuBERT-ECG & 21,388 (17,084 / 2,146 / 2,158) & 21,388 & 23 & 10 & 500 / 100 \\
PTB-XL, ECG-FM & 21,388 (17,084 / 2,146 / 2,158) & 20,373 & 23 & 10 & 500 / 500 \\
Georgia & 10,344 (8,082 / 986 / 1,276) & 10,344 & 67 & 20 & 500 / 500 \\
ECG-Arrhythmia & 45,152 (35,764 / 4,417 / 4,971) & 45,152 & 94 & 20 & 500 / 500 \\
\bottomrule
\end{tabular}
\end{table*}

\subsection{Task Construction and Label Visibility}

For every dataset, we evaluate ten predefined class-order seeds,
$\{42,\ldots,51\}$.  An \emph{order seed} determines only the class
permutation and session partition; it is distinct from any model
initialization seed.  We select the number of sessions to control the number
of newly introduced labels per update, following the small class-batch setting
commonly used in class-incremental learning.
Thus, the 23 mapped PTB-XL labels are split into ten sessions (two or three
labels per session), whereas the 67 Georgia and 94 ECG-Arrhythmia labels are
split into twenty sessions (three or four, and four or five labels per
session, respectively).  Using ten sessions for the external streams would
instead introduce roughly seven or nine to ten labels at once.  This design
matches the incremental granularity across datasets; it does \emph{not} claim
to equalize the number of records per session.  Across the 200 generated
external sessions (ten orders times twenty sessions), the number of assigned
training records ranges from 5 to 1,783 for Georgia (median 337) and from 30
to 8,607 for ECG-Arrhythmia (median 1,028).  Thus, the fixed twenty-session
protocol is a granularity--support compromise: it caps each external label
batch at five labels while retaining a nonempty training stream, but
deliberately preserves the natural long-tail variation in session size.  The task constructor retries a candidate order only when at least one of the resulting sessions contains no training records.

Each multi-label ECG is assigned to one and only one session.  Let
$\mathcal{P}(x)$ be its in-scope positive labels and $f_c$ the training-set
frequency of label $c$.  The assignment anchor is
\begin{equation}
a(x)=\arg\min_{c\in\mathcal{P}(x)}\bigl(f_c,c\bigr),
\end{equation}
where the second argument gives a stable lexical tie break; $x$ is assigned to
the session containing $a(x)$.  The rarest-positive-label rule assigns each multi-label record to only one session while retaining its complete annotation in the data constructor.

At session $t$, the learner receives only target entries indexed by the
revealed label set $\mathcal{Y}_{\leq t}$.  Formally, for each record $i$,
\begin{equation}
\widetilde y_{i,c}^{(t)}=
\begin{cases}
y_{i,c}, & c\in\mathcal{Y}_{\leq t},\\
\mathrm{unobserved}, & c\notin\mathcal{Y}_{\leq t}.
\end{cases}
\label{eq:future_label_mask}
\end{equation}
Future positive labels are therefore masked rather than converted to negative targets. They do not enter online analytic statistics, prevalence estimates, Rank-TBR, or LOR validation targets. Evaluation after session $t$ is likewise restricted to $\mathcal{Y}_{\leq t}$. The capacity, $\alpha$, and other fixed model hyperparameters are selected offline before the continual stream using the development split (including the complete label set at its last-session evaluation), then held fixed throughout the stream. This offline configuration selection is distinct from the reveal-time information available to the online learner.  No historical
ECG, feature, or label instance is replayed; only model parameters and
analytic sufficient statistics are retained.

\section{Appendix D: Backbone, Input Pipeline, and Implementation}
\label{app:backbone_implementation}

\subsection{Frozen Pretrained ECG Backbones}

We evaluate \textsc{TRACE} using HuBERT-ECG and ECG-FM, two ECG pretrained
foundation models (PTMs) with different pretraining objectives.
HuBERT-ECG uses masked prediction of iteratively refined discrete targets,
whereas ECG-FM combines ECG-specific augmentation, contrastive learning, and
continuous-signal masking~\citep{coppola2024hubertecg,mckeen2025ecgfm}. This choice
tests the method under distinct pretrained feature geometries rather than
under two checkpoints produced by the same recipe. In all \textsc{TRACE}
experiments, every PTM parameter is frozen; the online learner updates only
analytic sufficient statistics and decision quantities.

\begin{table*}[t]
\centering
\caption{Frozen PTM configurations. The listed readout view is the backbone representation used by baselines; TRACE additionally constructs fixed FMSE views. Both PTMs remain frozen.}
\label{tab:backbone_config}
\small
\setlength{\tabcolsep}{0pt}
\renewcommand{\arraystretch}{1.08}
\begin{tabular}{@{}p{0.17\textwidth}p{0.53\textwidth}p{0.26\textwidth}@{}}
\toprule
\textbf{PTM} & \textbf{Checkpoint / representation} & \textbf{Readout view} \\
\midrule
HuBERT-ECG & \texttt{Hubert-ECG-base} & frozen pooled backbone feature \\
ECG-FM & \texttt{mimic\_iv\_ecg\_}\newline\texttt{physionet\_pretrained} & encoder-out mean pool \\
\bottomrule
\end{tabular}
\end{table*}

\subsection{Pretraining Corpus Overlap}

The source corpora used for self-supervised pretraining overlap with the ECG sources used for downstream evaluation: HuBERT-ECG includes PTB-XL and Georgia, while ECG-FM includes data from the PhysioNet Challenge collection covering PTB-XL, Georgia, and the Chapman--Shaoxing/Ningbo source underlying ECG-Arrhythmia. This is pretraining exposure to ECG signals or their distributions, not downstream supervised diagnostic-label training. 

\subsection{PTM-specific Input Pipeline}

Each waveform is read from its WFDB record and reordered to the canonical
twelve-lead layout used by the corresponding loader. We preserve each PTM's
native preprocessing rather than force a common crop duration. For
HuBERT-ECG, each record is globally min--max normalized to $[-1,1]$, truncated
or right-zero-padded to 1,000 samples, and divided into two consecutive
500-sample crops. Token features are mean pooled within each crop; the two
crop features are then combined by element-wise maximum pooling. PTB-XL uses
\texttt{filename\_lr} at 100~Hz in this stream.

For ECG-FM, each record is globally $z$-score normalized, truncated or
right-zero-padded to 5,000 samples, and supplied as a $12\times5{,}000$
lead-major tensor. The representation is obtained by mean pooling
\texttt{encoder\_out}. PTB-XL uses \texttt{filename\_hr} at 500~Hz in this
stream. Georgia and ECG-Arrhythmia records are read at their released
500~Hz sampling rate without resampling. Thus, each PTM pipeline fixes the sample count rather than the physical duration across PTMs.

\begin{table*}[t]
\centering
\caption{PTM-specific waveform processing.}
\label{tab:input_pipeline}
\small
\setlength{\tabcolsep}{0pt}
\renewcommand{\arraystretch}{1.08}
\begin{tabular}{@{}p{0.17\textwidth}p{0.24\textwidth}p{0.17\textwidth}p{0.16\textwidth}p{0.22\textwidth}@{}}
\toprule
\textbf{PTM} & \textbf{Normalization} & \textbf{Input shape} & \textbf{Sampling rate} & \textbf{Pooling} \\
\midrule
HuBERT-ECG & min--max to $[-1,1]$ & $2\times500$ & PTB-XL: 100 Hz & token mean;\newline crop maximum \\
ECG-FM & global $z$-score & $12\times5{,}000$ & PTB-XL: 500 Hz & \texttt{encoder\_out} mean \\
\bottomrule
\end{tabular}
\end{table*}

\paragraph{Shallow-view extraction layer.}
Table~\ref{tab:app_shallow_layer_choice} compares shallow-view extraction
from the first three frozen encoder layers on PTB-XL. The second layer
achieves the highest Macro-AUC on both backbones.

\par\medskip
\noindent\begin{minipage}{\columnwidth}
\centering
\captionof{table}{Macro-AUC (\%) for shallow-view extraction layers on PTB-XL.}
\label{tab:app_shallow_layer_choice}
\small
\setlength{\tabcolsep}{3pt}
\renewcommand{\arraystretch}{1.05}
\begin{tabular*}{\linewidth}{@{}l@{\extracolsep{\fill}}cc@{}}
\toprule
\textbf{Layer} & \textbf{HuBERT-ECG} & \textbf{ECG-FM} \\
\midrule
L1 & 82.43 & 84.73 \\
L2 & \textbf{83.00} & \textbf{85.69} \\
L3 & 82.52 & 85.26 \\
\bottomrule
\end{tabular*}
\end{minipage}\par\medskip

\subsection{Runtime Environment}

\begin{table}[t]
\centering
\caption{Runtime environment for the reported experiments.}
\label{tab:runtime_environment}
\renewcommand{\arraystretch}{1.03}
\setlength{\tabcolsep}{0pt}
\small
\begin{tabular}{@{}p{0.33\linewidth}p{0.63\linewidth}@{}}
\toprule
\textbf{Item} & \textbf{Configuration} \\
\midrule
Operating system & Linux 6.8.0-84-generic \\
Python / PyTorch & 3.9.23 / 2.8.0 \\
Transformers / WFDB & 4.27.1 / 4.3.0 \\
NumPy / pandas / SciPy & 2.0.2 / 2.3.3 / 1.13.1 \\
CUDA runtime & 12.8 \\
GPU & 7 $\times$ NVIDIA GeForce RTX 5090 (31.37\,GiB each) \\
\bottomrule
\end{tabular}
\end{table}

\section{Appendix E: Baseline Details}
\label{app:baselines}

\subsection{Baseline Families}

\textbf{Joint and sequential naive references.}
Joint and sequential linear probing provide, respectively, a non-continual joint-data reference and the most direct sequential reference under the shared frozen-backbone setting. The latter updates only the expanding diagnostic linear head from one
session to the next, quantifying sequential adaptation and forgetting.

\textbf{Prompt methods.}
L2P, DualPrompt, and S-Prompt++ use learnable prompt pools or
task/context-conditioned parameters to modulate a frozen backbone. In ECG, these methods test whether coarse task routing provides sufficient discrimination between highly similar diagnostic labels.

\textbf{Statistical methods.}
SimpleCIL classifies frozen features with class prototypes. RanPAC first
applies a fixed random expansion and then updates an analytic classifier from
streaming sufficient statistics. Neither continually updates the backbone.

\textbf{Other continual-learning baselines.}
MOS uses adapter merging and self-reflective retrieval to reduce parameter- and
retrieval-level forgetting; CL-LoRA separates task-shared from task-specific
LoRA; and TUNA combines task-specific and universal adapters to balance task-specific adaptation with the preservation of shared representations.

The main-text comparison additionally includes CDS, RSIAT, and Fly-CL.
All three follow the same input processing, session assignment, future-label
masking, seen-label evaluation, and ten predefined label orders (42--51)
as \textsc{TRACE}. CDS retains Adaptive Prototype Rectification and Structural Consistency
Constraint. In our ECG-FM adaptation, it consumes frozen
\texttt{encoder\_out\_mean\_pool} features, trains one residual bottleneck
adapter, and retains positive prototypes, diagonal covariances, and counts.
RSIAT uses one shared residual bottleneck adapter: the first session performs
representation steering, whereas later sessions align the update using a
frozen previous adapter and residual autoencoder; it has neither an adapter
bank nor task-ID routing. Fly-CL applies one fixed sparse random expansion,
top-$k$ winner-take-all coding, and a streaming ridge solve to frozen ECG-FM
features; its projection is sampled only once, and the method does not require training any additional adapter parameters.

\subsection{Backbone Features, Data Access, and Classifier Heads}

In the main comparison, external methods use the corresponding frozen backbone representations, not TRACE's augmented FMSE representation $\Phi$. Joint Linear Probe fits a linear diagnostic head using all-task training data and is explicitly a non-continual reference; Sequential Linear Probe updates its head in task order without storing previous ECGs. SimpleCIL and RanPAC use the same base backbone features with prototype or streaming analytic heads, while prompt and adapter methods employ their original trainable modules and multi-label diagnostic heads on the ECG input interface. TRACE alone uses the fixed FMSE expansion and per-revealed-label analytic accumulation in the main table. The FMSE-matched RanPAC comparison in Appendix G isolates feature access from the incremental readout mechanism.

\subsection{Migration from General Continual Learning to ECG}

Most external baselines were originally developed for images or general
pretrained Transformers. We therefore do not directly reuse a visual training
recipe. Every method receives the shared standardized 12-lead ECG input and
the corresponding ECG PTM representation; its image classifier is replaced by
an expanding multi-label diagnostic head. The head expands only when labels
are revealed, supervision is restricted to revealed entries of each multi-hot
target, and evaluation uses only the cumulative seen-label set.

For methods defined on frozen features, the input is the common pooled ECG
representation. For methods that intrinsically require prompts, adapters, or
LoRA, the backbone remains frozen and only the method-specific module and
diagnostic head are optimized. Thus, the comparison tests continual-learning
mechanisms rather than differences in input modality, data split, or label
visibility. Joint variants serve as offline references; sequential variants retain neither historical ECG records nor feature batches.

\subsection{Hyperparameter Policy}

For every external baseline, we retain the reference implementation's
algorithmic structure and recommended settings whenever they do not depend on
a visual input interface. Only a pre-specified, ECG-transfer-relevant subset
of hyperparameters is selected using validation performance, such as residual
adapter width, LoRA target modules/rank, or random-expansion dimension and
sparsity. All other internal settings follow the corresponding reference
configuration. Test data are never used for hyperparameter selection.

\begin{table*}[t]
\centering
\caption{Unified ECG migration and validation-selected parameter categories.}
\label{tab:baseline_migration}
\renewcommand{\arraystretch}{1.06}
\setlength{\tabcolsep}{3.0pt}
\small
\begin{tabular}{@{}>{\raggedright\arraybackslash}p{0.21\textwidth}>{\raggedright\arraybackslash}p{0.37\textwidth}>{\raggedright\arraybackslash}p{0.38\textwidth}@{}}
\toprule
\textbf{Baseline family} & \textbf{Unified ECG migration} & \textbf{Validated ECG-relevant choices} \\
\midrule
Joint/sequential linear probe &
Shared ECG input, diagnostic output dimension, revealed-label supervision,
session protocol, and seen-label evaluation. &
Linear-head training schedule. \\
L2P, DualPrompt, and S-Prompt++ &
Image patch/ViT interface and image classifier are replaced by the ECG PTM
interface and revealed-label multi-label diagnostic head. &
Prompt length, pool size, routing parameters, and learning rate. \\
SimpleCIL and RanPAC &
Frozen pooled ECG features; prototypes or analytic columns are created only
for seen diagnoses. &
Projection dimension and analytic regularization required by the ECG feature
interface. \\
MOS, CL-LoRA, and TUNA &
Frozen ECG PTM and diagnostic head replace visual backbone/classifier; session
and masking protocol are unchanged. &
Target modules, capacity, and training schedule; other internal settings follow
the reference implementation. \\
CDS, RSIAT, and Fly-CL &
Frozen ECG features, multi-label diagnostic readout, strict future-label mask,
and seen-only evaluation. &
Final settings are reported in Table~\ref{tab:baseline_2026_config}. \\
\bottomrule
\end{tabular}
\end{table*}

\begin{table*}[t]
\centering
\caption{Verified final configurations for the newly added ECG baselines.}
\label{tab:baseline_2026_config}
\renewcommand{\arraystretch}{1.05}
\setlength{\tabcolsep}{2.8pt}
\small
\begin{tabular}{@{}>{\raggedright\arraybackslash}p{0.11\textwidth}>{\raggedright\arraybackslash}p{0.38\textwidth}>{\raggedright\arraybackslash}p{0.36\textwidth}>{\raggedright\arraybackslash}p{0.08\textwidth}@{}}
\toprule
\textbf{Method} & \textbf{ECG implementation} & \textbf{Method-specific parameters} & \textbf{Backbone} \\
\midrule
CDS &
One residual bottleneck adapter over frozen ECG features; positive prototypes,
diagonal covariances, and counts persist across sessions. &
Adapter width $64$; ridge $\lambda=10^{-3}$; three epochs/session; learning
rate $10^{-4}$; SCC weight $1.0$; raw-feature extraction micro-batch $4$. &
Frozen \\
RSIAT &
One residual bottleneck adapter over frozen ECG features; first-session
steering and later residual-autoencoder alignment to the frozen previous
adapter. &
Adapter width $64$; AE code $128$; ridge $\lambda=10^{-3}$; three
epochs/session; learning rate $10^{-4}$; $\beta=1.0$, $\gamma=0.1$, margin
$0.5$; extraction micro-batch $4$. &
Frozen \\
Fly-CL &
One-time fixed sparse expansion, top-$k$ winner-take-all coding, and streaming
ridge readout over frozen ECG features. &
Ridge $\lambda=10^{-3}$; expansion $4096$; synaptic degree $100$; coding
level $0.01$; projection seed $2026$. &
Frozen \\
\bottomrule
\end{tabular}
\end{table*}

The three methods use batch size $64$, strict future-label masking, no raw
replay, and the common session protocol. Ridge denotes the regularization used
by the analytic classifier. The archived \texttt{run\_config.json} for each
dataset remains the authoritative record of the executed configuration.

\subsection{Validation-Matched Threshold Comparison}

The main comparison uses the original baselines' default binary decision
rule (score $>0$, equivalent to a sigmoid-probability threshold of $0.5$ for logit-based classifiers).
For a matched decision-level comparison on PTB-XL/HuBERT-ECG, thresholds
for competing methods are selected using current-session validation Macro-F1,
as for TRACE's LOR adjustment. Table~\ref{tab:app_valmatched_f1} reports
the resulting final Macro-F1. TRACE achieves the highest F1 among the continual-learning methods shown, while Joint Linear Probe serves as an offline reference using all-task training data.

\begin{table}[t]
\centering
\caption{Final Macro-F1 (\%) with validation-matched threshold selection on PTB-XL/HuBERT-ECG.}
\label{tab:app_valmatched_f1}
\small
\setlength{\tabcolsep}{4pt}
\begin{tabular*}{\linewidth}{@{}l@{\extracolsep{\fill}}r@{}}
\toprule
\textbf{Method} & \textbf{Macro-F1 (\%)} \\
\midrule
TRACE & \textbf{17.31} \\
S-Prompt++ & 16.84 \\
RanPAC & 14.16 \\
\midrule
Joint Linear Probe (offline) & 37.69 \\
\bottomrule
\end{tabular*}
\end{table}

\section{Appendix F: Complete Main Results}
\label{app:complete_results}

\subsection{Evaluation Metrics}

The main results use task-wise macro-averaged metrics over the revealed
labels. For a task--label pair, ROC-AUC is computed from continuous scores
and omitted when the targets contain only one class. F1 is computed from
binary predictions, with zero assigned to pairs without positive targets.
Task-balanced Macro-F1 averages the task-wise Macro-F1 values rather than
pooling the records across tasks. Final performance is evaluated after the
last session. BWT-AUC and BWT-F1 measure the average change in the respective
historical task scores from their introduction to the final session. Since
the revealed label set expands, these BWT measures may also reflect changes
in label coverage. In contrast, the fixed-label diagnostic in Appendix G
keeps the evaluated label set fixed. Appendix H computes pooled-label Macro-F1 by averaging label-wise F1 on pooled final-stage test records.

\subsection{Complete Decision-Level Results}

The main paper reports Macro-AUC and BWT-AUC as the primary ranking and
retention metrics. To avoid duplicating these results, Table~\ref{tab:overall_results_f1}
provides the complementary decision-level results: final Macro-F1 and BWT-F1
for every PTM, dataset, and baseline in the main comparison. All values are percentages (mean $\pm$ standard deviation), with the same row order and method categories as the Macro-AUC table.

\begin{table*}[t]
\centering
\small
\setlength{\tabcolsep}{1.0pt}
\caption{
Overall Macro-F1 and BWT-F1 performance comparison, reported as percentages
(mean $\pm$ standard deviation). 
}
\label{tab:overall_results_f1}
\begin{tabular}{@{}>{\raggedright\arraybackslash}p{0.62in}>{\raggedright\arraybackslash}p{0.48in}>{\raggedright\arraybackslash}p{1.03in}rrrrrr@{}}
\toprule
\multirow{2.5}{*}{\textbf{PTM}}
& \multirow{2.5}{*}{\textbf{Type}}
& \multirow{2.5}{*}{\textbf{Method}}
& \multicolumn{2}{c}{\textbf{PTB-XL}}
& \multicolumn{2}{c}{\textbf{Georgia}}
& \multicolumn{2}{c}{\textbf{ECG-Arrhythmia}} \\
\cmidrule(lr){4-5}
\cmidrule(lr){6-7}
\cmidrule(lr){8-9}
& &
& \shortstack{\textbf{F1}\\$(\uparrow)$}
& \shortstack{\textbf{BWT-F1}\\$(\uparrow)$}
& \shortstack{\textbf{F1}\\$(\uparrow)$}
& \shortstack{\textbf{BWT-F1}\\$(\uparrow)$}
& \shortstack{\textbf{F1}\\$(\uparrow)$}
& \shortstack{\textbf{BWT-F1}\\$(\uparrow)$} \\
\midrule

\multirow{14}{0.62in}{HuBERT-ECG}
& \multirow{2}{*}{Naive}
& Joint Linear Probe
& \mstd{7.14}{0.48} & ---
& \mstd{0.07}{0.01} & ---
& \mstd{1.51}{0.06} & --- \\

&
& Sequential Linear Probe
& \mstd{1.13}{0.61} & \mstd{-9.84}{0.73}
& \mstd{0.46}{0.38} & \mstd{-3.42}{0.68}
& \mstd{0.28}{0.10} & \mstd{-2.71}{0.47} \\
\cmidrule(lr){2-9}

& \multirow{3}{*}{Prompt}
& L2P
& \mstd{1.13}{0.61} & \mstd{-9.50}{0.63}
& \mstd{0.46}{0.38} & \mstd{-3.38}{0.75}
& \mstd{0.15}{0.04} & \mstd{-2.59}{0.46} \\

&
& DualPrompt
& \mstd{1.13}{0.61} & \mstd{-9.43}{0.77}
& \mstd{0.46}{0.38} & \mstd{-3.45}{0.72}
& \mstd{0.18}{0.01} & \mstd{-2.61}{0.48} \\

&
& S-Prompt++
& \mstd{16.40}{5.05} & \mstd{-8.77}{3.17}
& \mstd{3.61}{0.47} & \mstd{-2.74}{1.15}
& \mstd{2.97}{0.07} & \mstd{-1.96}{0.50} \\
\cmidrule(lr){2-9}

& \multirow{3}{*}{Statistics}
& SimpleCIL
& \mstd{10.23}{0.44} & \mstd{0.00}{0.00}
& \mstd{5.59}{0.06} & \mstd{0.00}{0.00}
& \mstd{4.25}{0.09} & \mstd{0.00}{0.00} \\

&
& RanPAC
& \mstd{11.63}{0.57} & \mstd{-9.33}{2.17}
& \mstd{6.05}{0.07} & \mstd{-4.22}{1.59}
& \mstd{4.73}{0.15} & \mstd{-3.17}{0.14} \\

&
& Fly-CL
& \mstd{11.10}{0.53} & \mstd{-9.10}{1.92}
& \mstd{5.73}{0.07} & \mstd{-4.06}{1.71}
& \mstd{4.48}{0.09} & \mstd{-3.02}{0.18} \\
\cmidrule(lr){2-9}

& \multirow{5}{*}{\shortstack{Other\\PEFT}}
& MOS
& \mstd{4.82}{1.48} & \mstd{-5.56}{1.74}
& \mstd{2.70}{1.93} & \mstd{-1.20}{1.52}
& \mstd{3.16}{0.52} & \mstd{-0.31}{0.86} \\

&
& CL-LoRA
& \mstd{8.88}{0.47} & \mstd{1.35}{1.54}
& \mstd{4.17}{0.39} & \mstd{1.30}{0.35}
& \mstd{3.09}{0.19} & \mstd{1.26}{0.15} \\

&
& TUNA
& \mstd{1.24}{0.73} & \mstd{-6.52}{0.79}
& \mstd{0.46}{0.37} & \mstd{-2.63}{0.24}
& \mstd{0.44}{0.24} & \mstd{-2.09}{0.31} \\

&
& CDS
& \mstd{12.22}{0.65} & \mstd{-9.15}{2.13}
& \mstd{6.02}{0.13} & \mstd{-4.53}{1.57}
& \mstd{5.12}{0.02} & \mstd{-2.81}{0.32} \\

&
& RSIAT
& \mstd{12.15}{0.39} & \mstd{-9.29}{2.56}
& \mstd{6.07}{0.06} & \mstd{-4.48}{1.61}
& \mstd{5.12}{0.11} & \mstd{-2.83}{0.43} \\
\cmidrule(lr){2-9}

& Ours
& \textbf{TRACE}
& \mstd{\textbf{17.31}}{1.19} & \mstd{-11.72}{3.25}
& \mstd{\textbf{7.96}}{0.36} & \mstd{-4.64}{2.42}
& \mstd{\textbf{7.83}}{1.06} & \mstd{-4.24}{0.90} \\
\midrule

\multirow{14}{0.62in}{ECG-FM}
& \multirow{2}{*}{Naive}
& Joint Linear Probe
& \mstd{21.64}{1.94} & ---
& \mstd{8.02}{0.05} & ---
& \mstd{11.63}{0.12} & --- \\

&
& Sequential Linear Probe
& \mstd{2.48}{1.17} & \mstd{-11.29}{0.86}
& \mstd{1.10}{0.40} & \mstd{-4.65}{0.75}
& \mstd{1.97}{0.48} & \mstd{-3.56}{0.78} \\
\cmidrule(lr){2-9}

& \multirow{3}{*}{Prompt}
& L2P
& \mstd{2.45}{1.15} & \mstd{-10.86}{0.96}
& \mstd{0.79}{0.44} & \mstd{-4.35}{0.90}
& \mstd{1.43}{0.54} & \mstd{-3.70}{0.84} \\

&
& DualPrompt
& \mstd{2.49}{1.18} & \mstd{-11.91}{0.90}
& \mstd{1.01}{0.39} & \mstd{-4.95}{0.59}
& \mstd{1.79}{0.53} & \mstd{-3.67}{0.84} \\

&
& S-Prompt++
& \mstd{18.97}{5.65} & \mstd{-9.04}{1.74}
& \mstd{4.47}{0.41} & \mstd{-3.04}{0.50}
& \mstd{4.04}{0.21} & \mstd{-2.63}{0.56} \\
\cmidrule(lr){2-9}

& \multirow{3}{*}{Statistics}
& SimpleCIL
& \mstd{10.28}{0.43} & \mstd{0.01}{0.01}
& \mstd{5.64}{0.06} & \mstd{0.02}{0.01}
& \mstd{4.54}{0.12} & \mstd{0.14}{0.01} \\

&
& RanPAC
& \mstd{11.85}{0.38} & \mstd{-10.30}{1.63}
& \mstd{6.59}{0.06} & \mstd{-4.31}{1.82}
& \mstd{5.39}{0.11} & \mstd{-3.17}{0.22} \\

&
& Fly-CL
& \mstd{11.21}{0.36} & \mstd{-9.51}{1.67}
& \mstd{6.33}{0.05} & \mstd{-4.12}{1.83}
& \mstd{5.21}{0.12} & \mstd{-3.15}{0.17} \\
\cmidrule(lr){2-9}

& \multirow{5}{*}{\shortstack{Other\\PEFT}}
& MOS
& \mstd{6.80}{3.22} & \mstd{-5.14}{2.08}
& \mstd{3.02}{1.76} & \mstd{-2.07}{1.66}
& \mstd{2.62}{1.57} & \mstd{-1.14}{1.69} \\

&
& CL-LoRA
& \mstd{13.35}{0.62} & \mstd{2.47}{1.48}
& \mstd{6.15}{0.34} & \mstd{1.58}{0.77}
& \mstd{5.26}{0.45} & \mstd{1.80}{0.15} \\

&
& TUNA
& \mstd{3.90}{0.90} & \mstd{-11.32}{2.20}
& \mstd{2.77}{1.27} & \mstd{-3.14}{0.99}
& \mstd{2.17}{2.60} & \mstd{-2.79}{2.32} \\

&
& CDS
& \mstd{12.27}{0.05} & \mstd{-9.56}{1.85}
& \mstd{6.85}{0.14} & \mstd{-4.17}{2.05}
& \mstd{5.62}{0.14} & \mstd{-2.82}{0.39} \\

&
& RSIAT
& \mstd{12.30}{0.23} & \mstd{-9.60}{1.75}
& \mstd{6.84}{0.11} & \mstd{-4.17}{1.99}
& \mstd{5.82}{0.11} & \mstd{-2.72}{0.41} \\
\cmidrule(lr){2-9}

& Ours
& \textbf{TRACE}
& \mstd{\textbf{18.80}}{0.45} & \mstd{-9.21}{2.64}
& \mstd{\textbf{12.30}}{0.32} & \mstd{-2.09}{3.41}
& \mstd{\textbf{12.58}}{0.46} & \mstd{-5.55}{0.57} \\

\bottomrule
\end{tabular}
\end{table*}

\section{Appendix G: Additional Mechanism Analyses of TRACE}
\label{app:mechanism}

This appendix expands the mechanism experiments summarized in the main text.
It separates representation enrichment from analytic readout, enumerates all
fixed FMSE branch combinations, examines the geometry of minority and hard
diagnoses, and compares analytic operating-point strategies. Unless otherwise
specified, values are percentages (mean $\pm$ standard deviation) under the
same replay-free multi-label continual-learning protocol as the main results.

\subsection{Complete TRACE Component Ablations}
\label{app:trace_ablation}

FMSE enriches the fixed representation before analytic accumulation, whereas
Rank-TBR and LOR operate at readout time. We therefore remove one FMSE branch
at a time while retaining the normalized remaining branches and the complete
readout. We also retain Full FMSE while removing Rank-TBR, LOR, or both, separating AUC-based ranking quality from threshold-dependent F1.

\begin{table*}[t]
\centering
\caption{Complete TRACE component ablation on PTB-XL with HuBERT-ECG. AUC and
F1 are final seen-label metrics; BWT uses the corresponding metric.}
\label{tab:app_trace_ablation}
\small
\setlength{\tabcolsep}{3.5pt}
\renewcommand{\arraystretch}{1.05}
\begin{tabular*}{\textwidth}{@{}l@{\extracolsep{\fill}}cccc@{}}
\toprule
\textbf{Setting} & \textbf{AUC} & \shortstack{\textbf{BWT}\\\textbf{AUC}} & \textbf{F1} & \shortstack{\textbf{BWT}\\\textbf{F1}} \\
\midrule
\textbf{Full TRACE} & \mstd{83.00}{0.85} & \mstd{1.24}{0.91} & \mstd{17.31}{1.19} & \mstd{-11.72}{3.25} \\
\midrule
w/o CMP & \mstd{82.13}{0.79} & \mstd{1.67}{0.79} & \mstd{17.13}{0.56} & \mstd{-10.97}{2.73} \\
w/o Shallow View & \mstd{82.59}{0.99} & \mstd{0.47}{0.79} & \mstd{16.70}{0.55} & \mstd{-11.09}{3.22} \\
w/o LMM & \mstd{80.25}{1.51} & \mstd{1.45}{1.16} & \mstd{16.47}{0.65} & \mstd{-10.45}{2.67} \\
\midrule
w/o Rank-TBR + LOR & \mstd{83.01}{0.85} & \mstd{1.25}{0.93} & \mstd{12.03}{0.53} & \mstd{-9.62}{2.33} \\
w/o Rank-TBR & \mstd{83.00}{0.85} & \mstd{1.24}{0.91} & \mstd{17.30}{1.13} & \mstd{-11.55}{2.84} \\
w/o LOR & \mstd{82.99}{0.85} & \mstd{1.23}{0.92} & \mstd{16.83}{0.77} & \mstd{-11.60}{2.68} \\
\bottomrule
\end{tabular*}
\end{table*}

Removing any FMSE branch decreases final AUC or F1. The largest AUC drop occurs
without LMM ($83.00\%\rightarrow80.25\%$), consistent with the value of
lead-resolved multiscale morphology. CMP adds complementary fixed clinical
measurements, while the Shallow View provides an intermediate frozen
foundation representation before deeper aggregation. The branches are
complementary rather than symmetric: LMM has the strongest overall effect,
whereas CMP and the Shallow View contribute distinct evidence.

For these representation rows, the analytic update rule and the complete
decision readout are held fixed. Each retained branch is projected as in the
full model, and the retained concatenation is renormalized before statistic
accumulation. The AUC changes therefore reflect the removal of fixed diagnostic evidence, with no changes to the optimizer, replay budget, or classifier used for continual learning.

The readout rows preserve AUC while revealing a substantial gap in threshold-dependent F1. Rank-TBR provides an imbalance-aware default decision point without altering ranking; LOR uses label prevalence, accumulated score moments, and a shared validation offset to adapt final decisions.

\subsection{Feature-Matched and Replay-Free Accumulation Controls}

With frozen backbone features, RanPAC reaches $74.72\%$ Macro-AUC on PTB-XL/HuBERT-ECG. Providing the same FMSE representation raises it to $80.52\%$. Table~\ref{tab:app_fmse_matched_analytic} compares RanPAC and TRACE under matched FMSE, isolating the effect of their analytic continual-learning readouts.

\begin{table}[t]
\centering
\caption{Analytic continual-learning comparison on identical FMSE features (PTB-XL/HuBERT-ECG, \%).}
\label{tab:app_fmse_matched_analytic}
\small
\setlength{\tabcolsep}{4pt}
\begin{tabular*}{\linewidth}{@{}l@{\extracolsep{\fill}}rr@{}}
\toprule
\textbf{Method} & \textbf{Macro-AUC} & \textbf{BWT-AUC} \\
\midrule
RanPAC + FMSE & 80.52 & $-1.05$ \\
TRACE + FMSE & \textbf{83.00} & $+1.24$ \\
\bottomrule
\end{tabular*}
\end{table}

To examine replay-free analytic accumulation, Table~\ref{tab:app_analytic_accumulation_controls} keeps FMSE fixed and varies the historical-data access used to fit the classifier. Accumulation retains earlier revealed-label supervision without replay and attains a final AUC close to offline joint fitting on both backbones.

\begin{table}[t]
\centering
\caption{Final Macro-AUC (\%) under fixed FMSE with different access to historical statistics.}
\label{tab:app_analytic_accumulation_controls}
\small
\setlength{\tabcolsep}{3pt}
\begin{tabular*}{\linewidth}{@{}l@{\extracolsep{\fill}}rrr@{}}
\toprule
\textbf{Backbone} & \shortstack{\textbf{Current}\\\textbf{only}} & \shortstack{\textbf{Replay-free}\\\textbf{cumulative}} & \shortstack{\textbf{Offline}\\\textbf{joint}} \\
\midrule
HuBERT-ECG & 62.59 & \textbf{83.00} & 82.99 \\
ECG-FM & 67.03 & \textbf{85.69} & 85.69 \\
\bottomrule
\end{tabular*}
\end{table}

To test whether the representation gain comes merely from expanding feature dimensionality, additional dimension-matched fixed-feature controls use random expansion, ROCKET, scattering, and catch22 representations. The best reported Macro-AUC among these controls is $80.39\%$, below Full FMSE's $83.00\%$ on the same motivating setting. The comparison supports the value of ECG-specific physiological evidence rather than feature width alone.

\subsection{Complete FMSE Branch-Combination Analysis}
\label{app:fmse_branch}

The Foundation Anchor is retained in every variant. We enumerate all $2^3$
combinations of CMP, the Shallow View, and LMM. All branches are fixed before
continual learning; none uses replay, task identity, or session-wise feature
adaptation. Overall AUC is final seen-label Macro-AUC. Hard and Minority AUC use the predefined diagnosis sets from the main-text mechanism analysis and do not guide model selection.

CMP exposes low-cost global physiological measurements, including rhythm,
interval, waveform, lead-relation, and signal-quality descriptors. The Shallow
View retains earlier frozen foundation-model context that may be compressed by
deep aggregation. LMM retains local lead-resolved responses across multiple
temporal scales. The factorial analysis therefore examines how the views contribute complementary evidence, rather than simply increasing the feature dimension.

\begin{table}[t]
\centering
\caption{Complete FMSE branch-combination analysis on PTB-XL with HuBERT-ECG.}
\label{tab:app_fmse_branch_auc}
\small
\setlength{\tabcolsep}{1.0pt}
\renewcommand{\arraystretch}{1.08}
\begin{tabular}{@{}>{\raggedright\arraybackslash}p{1.05in}ccc@{}}
\toprule
\textbf{Representation} & \textbf{Overall} & \textbf{Hard} & \textbf{Minority} \\
\midrule
Anchor & \mstd{77.72}{1.37} & \mstd{70.50}{3.52} & \mstd{73.95}{9.12} \\
+ CMP & \mstd{79.41}{1.44} & \mstd{72.68}{2.74} & \mstd{77.04}{9.45} \\
+ Shallow & \mstd{79.10}{1.52} & \mstd{71.01}{2.38} & \mstd{73.11}{6.16} \\
+ LMM & \mstd{81.60}{0.90} & \mstd{77.52}{3.25} & \mstd{77.37}{7.86} \\
+ CMP + Shallow & \mstd{80.25}{1.51} & \mstd{72.11}{2.54} & \mstd{75.70}{6.33} \\
+ CMP + LMM & \mstd{82.59}{0.99} & \mstd{78.69}{2.93} & \mstd{79.59}{7.51} \\
+ LMM + Shallow & \mstd{82.13}{0.79} & \mstd{77.00}{0.47} & \mstd{77.47}{5.39} \\
\textbf{Full FMSE} & \mstd{\textbf{83.00}}{0.85} & \mstd{78.00}{0.18} & \mstd{\textbf{79.89}}{5.34} \\
\bottomrule
\end{tabular}
\end{table}

CMP improves Overall AUC from $77.72\%$ to $79.41\%$ and Minority AUC from
$73.95\%$ to $77.04\%$. LMM is the strongest individual branch, increasing
Overall and Hard AUC to $81.60\%$ and $77.52\%$, respectively. The combined branches are not redundant: the highest Hard AUC ($78.69\%$) is obtained with CMP+LMM, whereas the best Overall and Minority AUC are obtained with Full FMSE.

For a metric $M$ and branch $b$, its factorial main effect is
\begin{equation}
\Delta_b(M)=\frac{1}{|\mathcal{S}_b|}\sum_{S\in\mathcal{S}_b}
\left[M(S\cup\{b\})-M(S)\right],
\end{equation}
where $\mathcal{S}_b$ contains branch subsets not including $b$.

\begin{table}[t]
\centering
\caption{Main effects from the complete FMSE branch-combination analysis.}
\label{tab:app_fmse_main_effects}
\small
\setlength{\tabcolsep}{5pt}
\renewcommand{\arraystretch}{1.05}
\begin{tabular*}{\linewidth}{@{}l@{\extracolsep{\fill}}ccc@{}}
\toprule
\textbf{Branch} & \textbf{Overall} & \textbf{Hard} & \textbf{Minority} \\
\midrule
CMP & +1.18 & +1.36 & +2.58 \\
Shallow View & +0.79 & -0.32 & -0.45 \\
LMM & +3.21 & +6.23 & +3.63 \\
\bottomrule
\end{tabular*}
\end{table}

LMM has the largest average effect on all three AUC measures, and CMP provides
the next-largest average gain on the minority subset. The Shallow View has a
modest, interaction-dependent contribution: it improves the full fusion on
Overall and Minority AUC, but is not uniformly beneficial when considered in
isolation. Full FMSE achieves the best Overall and Minority AUC, with near-best Hard AUC.

\subsection{Representation Geometry of Minority and Hard Diagnoses}
\label{app:fmse_geometry}

The geometry analysis complements AUC and is not used for model selection.
Foundation Anchor and Full FMSE have different dimensions, so we compare
within-space cosine quantities rather than a shared PCA projection. For
representation $z(x)$, the positive-label prototype is
\begin{equation}
\mu_c=\operatorname{Norm}\left(\frac{1}{N_c}\sum_{i:y_{i,c}=1}z(x_i)\right).
\end{equation}
A record with multiple positive labels may contribute to their respective positive-label prototypes.

This within-space analysis is particularly appropriate for ECG. Diagnoses may
share rhythm, baseline morphology, or lead patterns, and co-positive labels are
clinically valid. A two-dimensional projection can visually merge meaningful
shared physiology with harmful residual overlap. Prototype margins and centered similarities instead quantify diagnosis-specific evidence within each native representation space.

For each displayed minority label $c$, a rival is selected once in the Anchor
space and retained for both representations:
\begin{equation}
r(c)=\arg\max_{d\ne c}\cos(\mu_c^{\mathrm{anchor}},\mu_d^{\mathrm{anchor}}).
\end{equation}
On exclusive-positive samples, the prototype boundary margin is
\begin{equation}
m_c(x)=\cos(z(x),\mu_c)-\cos(z(x),\mu_{r(c)}).
\end{equation}
Here, $y_c=1$ and $y_{r(c)}=0$. The exclusivity condition removes co-positive records that do not define a
binary competition. A larger margin indicates stronger evidence for the diagnosis itself relative to the same competing diagnosis.

\begin{table}[t]
\centering
\caption{Class-wise prototype boundary margins for representative minority
diagnoses. Rivals are fixed from the Foundation Anchor space.}
\label{tab:app_minority_margin}
\small
\setlength{\tabcolsep}{4pt}
\renewcommand{\arraystretch}{1.05}
\begin{tabular*}{\linewidth}{@{}ll@{\extracolsep{\fill}}ccc@{}}
\toprule
\textbf{Label} & \textbf{Fixed rival} & \textbf{Anchor} & \textbf{FMSE} & $\boldsymbol{\Delta}$ \\
\midrule
PMI & IVCD & 0.0015 & 0.0020 & +0.0005 \\
SEHYP & IVCD & 0.0012 & 0.0013 & +0.0001 \\
ILBBB & ISCA & 0.0020 & 0.0023 & +0.0003 \\
WPW & LVH & 0.0028 & 0.0027 & -0.0001 \\
RAO/RAE & IRBBB & 0.0022 & 0.0052 & +0.0029 \\
RVH & CRBBB & 0.0005 & 0.0016 & +0.0012 \\
\bottomrule
\end{tabular*}
\end{table}

Full FMSE increases the margin for five of six displayed minority labels, with
the largest changes for RAO/RAE and RVH. The improvement is predominant rather than uniform, as illustrated by the small decrease for WPW.

To analyze hard diagnoses after discounting their shared ECG component, we use
centered-prototype similarity:
\begin{equation}
\widetilde{\mu}_c=\operatorname{Norm}(\mu_c-\bar{\mu}),
\qquad S_{c,d}=\cos(\widetilde{\mu}_c,\widetilde{\mu}_d).
\end{equation}
Lower $S_{c,d}$ indicates less residual prototype overlap.

\begin{table}[t]
\centering
\caption{Centered-prototype similarity of displayed hard-diagnosis pairs.
Lower values indicate less residual overlap.}
\label{tab:app_hard_similarity}
\small
\setlength{\tabcolsep}{4pt}
\renewcommand{\arraystretch}{1.05}
\begin{tabular*}{\linewidth}{@{}l@{\extracolsep{\fill}}ccc@{}}
\toprule
\textbf{Hard pair} & \textbf{Anchor} & \textbf{FMSE} & $\boldsymbol{\Delta}$ \\
\midrule
ISCA -- IVCD & 0.800 & 0.791 & -0.009 \\
ISCA -- LAO/LAE & 0.770 & 0.784 & +0.014 \\
ISCA -- WPW & 0.764 & 0.729 & -0.035 \\
ISCA -- \_AVB & 0.872 & 0.866 & -0.006 \\
IVCD -- LAO/LAE & 0.947 & 0.934 & -0.013 \\
IVCD -- WPW & 0.545 & 0.434 & -0.111 \\
IVCD -- \_AVB & 0.935 & 0.875 & -0.060 \\
LAO/LAE -- WPW & 0.530 & 0.453 & -0.077 \\
LAO/LAE -- \_AVB & 0.951 & 0.916 & -0.035 \\
WPW -- \_AVB & 0.692 & 0.642 & -0.050 \\
\midrule
\textbf{Mean} & 0.7806 & 0.7424 & -0.0382 \\
\bottomrule
\end{tabular*}
\end{table}

Similarity decreases for nine of ten displayed pairs. The largest reductions
are IVCD--WPW ($-0.111$) and LAO/LAE--WPW ($-0.077$). The one increased pair
prevents a claim of uniform separation; the result instead supports reduced
residual entanglement for most displayed hard pairs.

\subsection{Analytic Operating-Point Strategies}
\label{app:readout}

FMSE determines the fixed score space, whereas multi-label ECG diagnosis
requires one binary decision for every seen label. Raw ridge scores provide useful within-label rankings, but the default zero threshold may not align with heterogeneous prevalence and decision requirements.

Both operating-point strategies use the same replay-free analytic statistics. Rank-TBR transfers an imbalance-aware default decision displacement from the balanced reference while preserving the original within-label ranking. LOR constructs label-specific statistical thresholds and selects one session-shared validation offset for final decisions. Neither strategy alters FMSE or the analytic weight directions.

The readout rows in Table~\ref{tab:app_trace_ablation} retain the same Full
FMSE features and analytic accumulation. The raw row removes both operating-point
adjustments; ``w/o Rank-TBR'' uses LOR on raw scores; and ``w/o LOR''
uses Rank-TBR with the default zero threshold. Thus, these comparisons
change only the score-to-decision stage. The ten-order results show the benefit of operating-point adaptation for binary decisions while keeping analytic score rankings fixed.

The decision-level improvement should also be distinguished from retention.
The ten-order ablation reports final F1 of $17.31\%$ and BWT-F1 of
$-11.72\%$ for full TRACE, versus $12.03\%$ and $-9.62\%$ for the raw
readout. BWT-F1 compares final historical-task performance with that at task introduction,
whereas final F1 measures the last-stage decisions. A larger final F1 does not imply a less negative BWT-F1; the thresholded gain at label introduction may differ from that at the last stage. In a fixed-label diagnostic, BWT-F1 and BWT-AUC are $-2.23$ and $+0.94$ percentage points, respectively. The readout stages do not change analytic score ordering and should not be interpreted as representation-level forgetting mitigation. The same diagnostic reports pooled and minority Macro-AP of $33.99\%$ and $11.17\%$, complementing ROC-AUC with a precision--recall-based ranking measure. For CLBBB, the corresponding precision and recall are $69.19\%$ and $90.12\%$, respectively.

\section{Appendix H: Additional Details for the Empirical Findings}
\label{app:empirical_findings}

This appendix provides the experimental definitions and detailed numerical
evidence for the three findings reported in the main text, together with a
separate decision-level analysis. These analyses use PTB-XL with HuBERT-ECG.
The label-order settings are specified for each analysis. The routing and
coordinate-compatibility studies use the displayed fixed order; the additional
decision analysis uses three strict-mask label orders (seeds 42--44) and reports
its evaluation protocol separately. These experiments investigate mechanisms rather than provide additional method rankings.

\subsection{Diagnostic Overlap and Sequential Difficulty}

For a label $c$, we form a prototype by averaging frozen backbone features of
its positive records and applying $\ell_2$ normalization. The pairwise
similarity shown in the main-text benchmark figure is the cosine similarity
between these prototypes. The same construction is used for the matched visual
reference, so the comparison measures the overlap of class-level feature
geometry rather than absolute feature magnitudes. We also report task-wise
Macro-AUC for sequential linear probing after each session. Each
trajectory is evaluated over successive sessions under a fixed label order,
beginning when the corresponding task is introduced. The broad overlap and fluctuating task trajectories motivate studying representation stability and fine-grained diagnostic evidence.

For completeness, Table~\ref{tab:app_benchmark_matched} gives all five
method-level values underlying the matched visual--ECG comparison in
the main-text benchmark figure. The comparison is descriptive, aiming to motivate the ECG continual-learning setting rather than to compare methods across datasets.

\begin{table}[t]
\centering
\caption{Matched benchmark summary used in the main-text benchmark figure.
ImageNet-R accuracy and PTB-XL Macro-AUC are reported as percentages.}
\label{tab:app_benchmark_matched}
\small
\setlength{\tabcolsep}{0pt}
\renewcommand{\arraystretch}{1.06}
\begin{tabular*}{\linewidth}{@{}l@{\extracolsep{\fill}}cc@{}}
\toprule
\textbf{Method} & \textbf{Visual ACC} & \textbf{ECG Macro-AUC} \\
\midrule
PEFT-FT & 69.80 & 61.38 \\
L2P & 71.30 & 64.69 \\
DualPrompt & 71.70 & 64.11 \\
S-Prompt++ & 71.20 & 50.41 \\
RanPAC & 83.50 & 74.72 \\
\bottomrule
\end{tabular*}
\end{table}

Table~\ref{tab:app_seq_lp_trajectory} reports the complete task-wise
trajectory of sequential linear probing under the fixed label order used in Fig.~\ref{fig:benchmark_all}(c). Each entry is evaluated after the session indexed by the row, and a dash denotes an unrevealed task. This trajectory illustrates diagnostic performance as new labels arrive.

\begin{table*}[t]
\centering
\caption{Complete task-wise Macro-AUC trajectory of sequential linear probing
on PTB-XL under a fixed label order.}
\label{tab:app_seq_lp_trajectory}
\small
\setlength{\tabcolsep}{2.2pt}
\renewcommand{\arraystretch}{1.04}
\begin{tabular}{c|rrrrrrrrrr}
\toprule
\textbf{After session} & \textbf{T1} & \textbf{T2} & \textbf{T3} & \textbf{T4} & \textbf{T5} & \textbf{T6} & \textbf{T7} & \textbf{T8} & \textbf{T9} & \textbf{T10} \\
\midrule
1  & .494 & -- & -- & -- & -- & -- & -- & -- & -- & -- \\
2  & .472 & .531 & -- & -- & -- & -- & -- & -- & -- & -- \\
3  & .363 & .537 & .459 & -- & -- & -- & -- & -- & -- & -- \\
4  & .328 & .542 & .462 & .583 & -- & -- & -- & -- & -- & -- \\
5  & .327 & .546 & .460 & .505 & .481 & -- & -- & -- & -- & -- \\
6  & .365 & .552 & .503 & .636 & .516 & .504 & -- & -- & -- & -- \\
7  & .352 & .507 & .512 & .626 & .480 & .508 & .461 & -- & -- & -- \\
8  & .394 & .517 & .540 & .610 & .488 & .528 & .531 & .590 & -- & -- \\
9  & .401 & .525 & .538 & .606 & .457 & .549 & .531 & .617 & .574 & -- \\
10 & .416 & .542 & .560 & .663 & .501 & .570 & .528 & .615 & .631 & .538 \\
\bottomrule
\end{tabular}
\end{table*}

\subsection{Details for Finding 1: Prompt Routing and Oracle Conditioning}

For S-Prompt++, let $r(x)$ be the selected task branch and $t(x)$ the task of
the record assignment. Routing accuracy is
\begin{equation}
 \operatorname{Acc}_{\rm route}=
 \frac{1}{N}\sum_{i=1}^{N}\mathbb{I}[r(x_i)=t(x_i)].
\end{equation}
The inferred condition uses $r(x)$, whereas the oracle condition forces the
branch $t(x)$ while keeping all other model components fixed. Their difference thus isolates the cost of task routing without treating the oracle as deployable.

Table~\ref{tab:app_prompt_routing} gives the final-session result of the
fixed-order diagnostic. Routing collapses towards a small subset of branches:
the final routing accuracy is $0.1233$. Oracle routing raises final Macro-AUC
from $0.4720$ to $0.5957$, confirming a substantial routing component. Yet oracle AUC varies across the ten task branches ($0.3802$ to $0.8389$), so correct branch selection alone does not uniformly resolve diagnostic discrimination.

\begin{table}[t]
\centering
\caption{Final S-Prompt++ routing diagnostic on the displayed PTB-XL order.
Oracle routing supplies the assigned task branch only for analysis.}
\label{tab:app_prompt_routing}
\small
\setlength{\tabcolsep}{0pt}
\renewcommand{\arraystretch}{1.08}
\begin{tabular*}{\linewidth}{@{}l@{\extracolsep{\fill}}cc@{}}
\toprule
\textbf{Quantity} & \textbf{Inferred} & \textbf{Oracle} \\
\midrule
Macro-AUC $(\uparrow)$ & 0.4720 & 0.5957 \\
Macro-F1 $(\uparrow)$ & 0.2489 & 0.4360 \\
\midrule
Routing accuracy $(\uparrow)$ & \multicolumn{2}{c}{0.1233} \\
\bottomrule
\end{tabular*}
\end{table}

For completeness, Table~\ref{tab:app_prompt_taskwise} reports every final
task branch rather than only the aggregate. The final confusion matrix in
Table~\ref{tab:app_prompt_confusion} makes the routing collapse explicit:
most assigned tasks are routed to branch T7, and high routing accuracy is retained only for records assigned to T7 itself.

\begin{table}[t]
\centering
\caption{Task-wise final S-Prompt++ routing diagnostic on the displayed
PTB-XL order. Gap denotes oracle AUC minus inferred AUC.}
\label{tab:app_prompt_taskwise}
\small
\setlength{\tabcolsep}{4.0pt}
\renewcommand{\arraystretch}{1.05}
\begin{tabular}{crrrr}
\toprule
\textbf{Task} & \textbf{Route acc.} & \textbf{Inferred AUC} & \textbf{Oracle AUC} & \textbf{Gap} \\
\midrule
T1 & 0.0164 & 0.4919 & 0.5084 & 0.0165 \\
T2 & 0.0175 & 0.5815 & 0.6031 & 0.0216 \\
T3 & 0.1163 & 0.5179 & 0.5153 & -0.0025 \\
T4 & 0.0000 & 0.5543 & 0.6841 & 0.1298 \\
T5 & 0.0000 & 0.4737 & 0.6842 & 0.2105 \\
T6 & 0.0077 & 0.4972 & 0.6052 & 0.1080 \\
T7 & 0.8859 & 0.3683 & 0.3802 & 0.0119 \\
T8 & 0.0591 & 0.4166 & 0.5228 & 0.1062 \\
T9 & 0.0986 & 0.4311 & 0.8389 & 0.4078 \\
T10 & 0.0311 & 0.3881 & 0.6147 & 0.2266 \\
\bottomrule
\end{tabular}
\end{table}

\begin{table*}[t]
\centering
\caption{Final row-normalized routing confusion matrix for S-Prompt++.
Rows are assigned task branches and columns are inferred task branches.}
\label{tab:app_prompt_confusion}
\small
\setlength{\tabcolsep}{2.0pt}
\renewcommand{\arraystretch}{1.04}
\begin{tabular}{c|rrrrrrrrrr}
\toprule
\textbf{Assigned} $\backslash$ \textbf{Inferred} & T1 & T2 & T3 & T4 & T5 & T6 & T7 & T8 & T9 & T10 \\
\midrule
T1 & .016 & .008 & .066 & .000 & .000 & .008 & .828 & .049 & .016 & .008 \\
T2 & .000 & .018 & .070 & .009 & .000 & .000 & .851 & .018 & .018 & .018 \\
T3 & .000 & .012 & .116 & .006 & .000 & .012 & .727 & .052 & .058 & .017 \\
T4 & .008 & .067 & .076 & .000 & .000 & .008 & .664 & .050 & .101 & .025 \\
T5 & .000 & .000 & .048 & .000 & .000 & .048 & .857 & .048 & .000 & .000 \\
T6 & .008 & .038 & .077 & .000 & .000 & .008 & .823 & .015 & .015 & .015 \\
T7 & .001 & .012 & .051 & .001 & .000 & .008 & .886 & .026 & .010 & .005 \\
T8 & .000 & .011 & .016 & .005 & .000 & .000 & .882 & .059 & .027 & .000 \\
T9 & .000 & .038 & .070 & .014 & .000 & .009 & .718 & .033 & .099 & .019 \\
T10 & .000 & .012 & .093 & .006 & .000 & .012 & .745 & .031 & .068 & .031 \\
\bottomrule
\end{tabular}
\end{table*}

We further compare prompted and prompt-suppressed scores under oracle routing.
Prompt suppression retains the prompt slots and downstream path but sets prompt
content to zero. Difficulty is defined solely by the true-label rank under the
prompt-suppressed score: rank $1$ is easy, ranks $2$--$5$ are medium, and
ranks above $5$ are hard. For a record $x$, the reported margin gain is the
change in the true-label score margin against its strongest competing label.
Table~\ref{tab:app_prompt_margin} shows that the gain is concentrated on easy
records, whereas medium and hard records have negative mean gains. This explains why oracle task conditioning alone is insufficient to consistently rescue near-miss diagnoses.

\begin{table}[t]
\centering
\caption{Oracle prompt-content diagnostic by prompt-suppressed true-label
rank. Positive-gain rate is the proportion of records with a positive margin
change.}
\label{tab:app_prompt_margin}
\small
\setlength{\tabcolsep}{4.0pt}
\renewcommand{\arraystretch}{1.08}
\begin{tabular}{lrrr}
\toprule
\textbf{Difficulty} & \textbf{Records} & \textbf{Mean margin gain} & \textbf{Positive-gain rate} \\
\midrule
Easy & 1,706 & $+0.2408$ & 0.9314 \\
Medium & 146 & $-0.2154$ & 0.0342 \\
Hard & 306 & $-0.0436$ & 0.3301 \\
\bottomrule
\end{tabular}
\end{table}

\subsection{Details for Finding 2: Stable but Incomplete Analytic Boundaries}

For a representative label pair $(c,d)$, we characterize the linear
pairwise boundary by its normal vector $v_{c,d}=w_c-w_d$. The rotation between
its introduction and the final session is
\begin{equation}
 \vartheta_{c,d}=
 \arccos\!\left(
 \frac{v_{c,d}^{\rm intro\top}v_{c,d}^{\rm final}}
 {\lVert v_{c,d}^{\rm intro}\rVert_2\lVert v_{c,d}^{\rm final}\rVert_2}
 \right).
\end{equation}
Table~\ref{tab:app_boundary_rotation} reports the mean and standard deviation
across ten label orders. RanPAC maintains nearly fixed pairwise directions,
whereas sequential linear probing substantially rotates several hard
boundaries. These observations establish the boundary-stability component of Finding~2.

\begin{table}[t]
\centering
\caption{Pairwise boundary rotation (degrees) across ten PTB-XL orders.}
\label{tab:app_boundary_rotation}
\small
\setlength{\tabcolsep}{4.0pt}
\renewcommand{\arraystretch}{1.06}
\begin{tabular}{lcc}
\toprule
\textbf{Pair} & \textbf{Sequential LP} & \textbf{RanPAC} \\
\midrule
AMI vs. IMI & $39.43\pm27.52$ & $0.44\pm0.44$ \\
AMI vs. NORM & $16.33\pm15.65$ & $0.26\pm0.06$ \\
LAFB/LPFB vs. NORM & $13.30\pm5.15$ & $0.22\pm0.10$ \\
IMI vs. NORM & $1.69\pm1.58$ & $0.16\pm0.12$ \\
\bottomrule
\end{tabular}
\end{table}

Stability is insufficient because the fixed representation does not expose all
fine-grained diagnostic evidence. In the main result protocol, RanPAC reaches
$74.72\pm2.04$ Macro-AUC, whereas the joint LoRA reference reaches
$82.88\pm2.52$. We also evaluated a uniform pairwise separation coefficient
$\lambda_{\rm sep}\in\{0,0.01,0.1,1.0\}$. As summarized in
Table~\ref{tab:app_separation_sweep}, increasing the constraint improves
pairwise wrong-order rate in the joint setting, but it does not transfer into
a monotonic sequential benefit. The strongest separation constraint reduces current, minority-old, and overall Macro-AUC, consistent with heterogeneous relations among ECG diagnostic labels.

\begin{table}[t]
\centering
\caption{Boundary-sharpening sensitivity. Wrong-order rates are shown for
joint and sequential training; AUC values are from sequential training.}
\label{tab:app_separation_sweep}
\small
\setlength{\tabcolsep}{2.8pt}
\renewcommand{\arraystretch}{1.05}
\begin{tabular*}{\linewidth}{@{}c@{\extracolsep{\fill}}rrrrr@{}}
\toprule
$\lambda_{\rm sep}$ & \shortstack{\textbf{Joint}\\\textbf{WO}} & \shortstack{\textbf{Seq.}\\\textbf{WO}} & \shortstack{\textbf{Current}\\\textbf{AUC}} & \shortstack{\textbf{Minority}\\\textbf{AUC}} & \shortstack{\textbf{Overall}\\\textbf{AUC}} \\
\midrule
0 & 93.83 & 72.61 & 62.44 & 59.27 & 59.73 \\
0.01 & 66.05 & 33.41 & 62.56 & 59.49 & 59.92 \\
0.1 & 13.35 & 45.60 & 61.74 & 59.59 & 59.94 \\
1.0 & 0.00 & 44.52 & 59.69 & 58.23 & 58.57 \\
\bottomrule
\end{tabular*}
\end{table}

\subsection{Details for Finding 3: Coordinate and Multi-label Compatibility}

We compare online statistics accumulated under session-dependent feature maps,
$(G_{\rm mix},Q_{\rm mix})$, with statistics recomputed by mapping the same
diagnostic probe records through the final feature map,
$(G_{\rm common},Q_{\rm common})$. The reported relative discrepancies are
\begin{equation}
 \operatorname{rel}(A,B)=\frac{\lVert A-B\rVert_F}{\lVert B\rVert_F},
 \quad A\in\{G_{\rm mix},Q_{\rm mix},W_{\rm mix}\}.
\end{equation}
Frozen features provide the coordinate-consistent reference. Table~\ref{tab:app_coordinate_consistency} shows that
both subspace protection variants reduce selected forms of drift at most
partially: none restores the equality between online and common-coordinate
statistics, and the classifier obtained with analytic-sensitive protection still exhibits a substantial discrepancy.

\begin{table}[t]
\centering
\caption{Unified-coordinate diagnostic on the displayed PTB-XL order.}
\label{tab:app_coordinate_consistency}
\small
\setlength{\tabcolsep}{3.8pt}
\renewcommand{\arraystretch}{1.06}
\begin{tabular}{lrrrr}
\toprule
\textbf{Variant} & $\mathbf{rel}_G$ & $\mathbf{rel}_Q$ & $\mathbf{rel}_W$ & \textbf{Center drift} \\
\midrule
Frozen & 0.0000 & 0.0000 & 0.0000 & 0.0000 \\
Plain PEFT & 0.0165 & 0.0116 & 0.4215 & 0.0103 \\
Orthogonal subspace & 0.0170 & 0.0119 & 0.4300 & 0.0106 \\
Analytic-sensitive & 0.0109 & 0.0079 & 0.5056 & 0.0077 \\
\bottomrule
\end{tabular}
\end{table}

For a session update, let $\Delta s_c(x)=s_c^{\rm after}(x)-s_c^{\rm before}(x)$.
We average this quantity over positive labels that are current, historical, or
future with respect to that update. For each record carrying both a current
and a historical positive label, a conflict occurs when the current-label
score increases while the historical-label score decreases; alignment requires
both to increase. Future-label annotations are used only after the update for
post-hoc diagnosis and never enter PEFT training, analytic-statistic updates,
or validation selection. Table~\ref{tab:app_local_global} demonstrates that
an improvement on current positives does not guarantee aligned changes on
co-positive historical labels.

\begin{table}[!ht]
\centering
\caption{Local--global multi-label compatibility diagnostic on the displayed
PTB-XL order. Score changes are task-averaged.}
\label{tab:app_local_global}
\small
\setlength{\tabcolsep}{3.0pt}
\renewcommand{\arraystretch}{1.06}
\begin{tabular*}{\linewidth}{@{}l@{\extracolsep{\fill}}rrrrr@{}}
\toprule
\textbf{Variant} & $\Delta s_{\rm cur}$ & $\Delta s_{\rm hist}$ & $\Delta s_{\rm fut}$ & \textbf{Conflict} & \textbf{Align} \\
\midrule
Frozen & 0.0000 & 0.0000 & 0.0000 & 0.0000 & 0.0000 \\
Plain PEFT & 0.0018 & 0.0001 & 0.0003 & 0.1724 & 0.3338 \\
Orthogonal subspace & 0.0017 & -0.0001 & 0.0003 & 0.1724 & 0.3303 \\
Analytic-sensitive & 0.0009 & 0.0010 & 0.0001 & 0.1867 & 0.2007 \\
\bottomrule
\end{tabular*}
\end{table}

The coordinate and local--global diagnostics use five sequential sessions,
eight statistic batches, four probe batches, and one PEFT epoch per session.
These diagnostic-scale experiments test the two structural properties above rather than establish a new PEFT performance ranking.

\subsection{Additional Analysis of Imbalanced Multi-Label Decisions}
\label{app:decision_finding}

The preceding findings motivate frozen representations and analytic
accumulation. We further examine whether stable analytic ranking is sufficient
for binary decisions under imbalanced multi-label ECG streams. The analysis
uses HuBERT-ECG/PTB-XL with the strict future-label mask and three
predefined label orders (seeds 42--44). For each order, we analyze the 23
revealed labels at the final stage. Thus, the 69 label--order observations
include repeated labels across orders and should not be treated as
69 distinct diagnoses.

\paragraph{Label imbalance and the ranking--decision gap.}
The median reveal-time training prevalence is $4.50\%$; 37/69
observations have prevalence below $5\%$, and 16/69 fall below $1\%$.
Despite a median per-label raw-score ROC-AUC of $0.842$, the median
per-label F1 at the default raw-score threshold of zero is only $0.082$.
In 23/69 cases, AUC is at least $0.80$ while default-threshold F1 is
below $0.10$. For example, in seed 42, CLBBB and CRBBB obtain raw AUCs
of $99.25\%$ and $98.45\%$ but zero-threshold F1 scores of $7.13\%$ and
$7.93\%$, respectively. These observations show that useful within-label ranking need not imply a suitable default binary decision.

\paragraph{Positive overprediction at the default threshold.}
We group labels by their reveal-time training prevalence, then compute
per-label test prevalence, raw predicted-positive rate, false-positive
rate (FPR), and false-negative rate (FNR) on the same pooled final-stage
test records. Table~\ref{tab:app_raw_overprediction} reports group means.
For labels below $5\%$ training prevalence, test prevalence is only
$1.42$--$1.69\%$, whereas the raw zero threshold predicts about
$61$--$63\%$ positives, with high FPR and relatively low FNR. Overprediction
also occurs in higher-prevalence groups. These results characterize a substantial mismatch between the raw default operating point and label prevalence.

\begin{table*}[t]
\centering
\caption{Raw zero-threshold decision diagnostics, grouped by reveal-time
training prevalence. Values are percentages; each row averages per-label
quantities on pooled final-stage test records within a seed.}
\label{tab:app_raw_overprediction}
\small
\setlength{\tabcolsep}{4.0pt}
\renewcommand{\arraystretch}{1.05}
\begin{tabular*}{\textwidth}{@{}cl@{\extracolsep{\fill}}rrrrr@{}}
\toprule
\textbf{Seed} & \textbf{Train prevalence} & \textbf{Labels} &
\textbf{Test prevalence} & \textbf{Predicted positive} & \textbf{FPR} & \textbf{FNR} \\
\midrule
42 & $<5\%$ & 13 & 1.69 & 62.94 & 62.53 & 6.14 \\
42 & $5$--$20\%$ & 5 & 6.53 & 66.61 & 64.44 & 0.73 \\
42 & $\geq20\%$ & 5 & 17.18 & 91.97 & 90.26 & 1.10 \\
43 & $<5\%$ & 12 & 1.62 & 60.82 & 60.33 & 10.45 \\
43 & $5$--$20\%$ & 7 & 6.24 & 69.06 & 67.30 & 6.18 \\
43 & $\geq20\%$ & 4 & 19.38 & 93.78 & 92.05 & 0.48 \\
44 & $<5\%$ & 12 & 1.42 & 61.50 & 61.12 & 6.96 \\
44 & $5$--$20\%$ & 8 & 9.09 & 71.85 & 69.25 & 1.69 \\
44 & $\geq20\%$ & 3 & 16.93 & 96.18 & 95.36 & 0.00 \\
\bottomrule
\end{tabular*}
\end{table*}

\paragraph{Fixed-score operating-point comparison.}
To distinguish threshold mismatch from insufficient discrimination, we
hold FMSE and the raw analytic weights fixed and vary only the decision
rules. Any validation-selected threshold uses the current-session
validation split; performance is measured on the pooled final-stage
held-out test records. This pooled-label Macro-F1 differs from the
task-balanced Macro-F1 reported in the main results and the
component ablation in Table~\ref{tab:app_trace_ablation}.

\begin{table}[t]
\centering
\caption{Decision-rule comparison on HuBERT-ECG/PTB-XL.
Pooled-label final Macro-F1 (\%). Results with standard deviations are
summarized over three strict-mask label orders; Full LOR is reported
as an aggregate pooled result.}
\label{tab:app_operating_points_pooled}
\small
\setlength{\tabcolsep}{4pt}
\renewcommand{\arraystretch}{1.06}
\begin{tabular*}{\linewidth}{@{}l@{\extracolsep{\fill}}c@{}}
\toprule
\textbf{Decision rule} & \textbf{Pooled Macro-F1} \\
\midrule
Raw zero & $12.56\pm0.18$ \\
Validation global & $28.16\pm1.10$ \\
LOR base ($\Delta=0$) & $30.79\pm0.39$ \\
Full LOR & $31.84$ \\
Validation label-wise & $16.77\pm1.17$ \\
\bottomrule
\end{tabular*}
\end{table}

Validation-optimized global thresholding substantially improves on the
raw zero threshold without changing the classifier. The
accumulated-statistics LOR base reaches $30.79\%$, compared with
$28.16\%$ for the validation-global threshold, highlighting the value
of label-specific statistical base operating points. In the fixed-score
comparison, full LOR improves pooled Macro-F1 from $12.56\%$ to
$31.84\%$.

\paragraph{Sparse current-session validation.}
A validation label-wise threshold can be optimized only when both positive
and negative examples of that label occur in the current-session validation
split. This condition holds for 6/23, 6/23, and 9/23 labels in seeds 42, 43,
and 44, respectively. The remaining 17, 17, and 14 labels fall back to the
raw zero threshold under this comparison's prespecified rule. The validation label-wise result in Table~\ref{tab:app_operating_points_pooled} is affected by this sparse support and the resulting default-threshold fallback for many previously seen labels. Accumulated reveal-time statistics offer an operating-point estimate when current-session validation is incomplete.

For descriptive context only, test-label oracles on the same pooled records
reach $28.65\pm0.99\%$ Macro-F1 with one shared threshold and
$35.75\pm0.18\%$ with independent per-label thresholds. Their
$7.10$-point mean difference indicates potential heterogeneity in
operating points, but these oracles use test labels and are never deployed
or used for model selection. Overall, the fixed-score analyses motivate rank-preserving and statistics-based operating-point adaptation for imbalanced multi-label ECG diagnosis.

\section{Appendix I: Efficiency, Memory, and Storage}
\label{app:efficiency_memory_storage}

We evaluate efficiency on the fixed ten-session PTB-XL/HuBERT-ECG stream, with batch size 64, four data-loader workers, and one GPU per run. Training time includes frozen ECG feature extraction and the complete replay-free session update. Inference latency is measured per record after warm-up, with CUDA synchronization. The reported peak dynamic GPU allocation during session update does not include the frozen backbone's total resident memory.

\subsection{Compute and Dynamic GPU Memory}

\par\medskip
\noindent\begin{minipage}{\columnwidth}
\centering
\captionof{table}{Computation and storage on PTB-XL/HuBERT-ECG. Persistent state includes registered float32 analytic buffers and excludes the shared backbone checkpoint and temporary solver tensors.}
\label{tab:app_efficiency_compute}
\small
\setlength{\tabcolsep}{1.5pt}
\renewcommand{\arraystretch}{1.08}
\begin{tabular*}{\linewidth}{@{}l@{\extracolsep{\fill}}ccc@{}}
\toprule
\textbf{Metric} & \shortstack{\textbf{Frozen}\\\textbf{analytic}} & \textbf{RanPAC} & \textbf{TRACE} \\
\midrule
Trainable parameters & 0 & 0 & 0 \\
Replay records & 0 & 0 & 0 \\
Feature dimension & 768 & 512 & 1280 \\
Train/session (s) & \shortstack[c]{$1.403$\\$\pm1.366$} & \shortstack[c]{$1.200$\\$\pm1.493$} & \shortstack[c]{$9.897$\\$\pm9.928$} \\
10 sessions (s) & 14.026 & 12.002 & 98.966 \\
Inference (ms/sample) & 0.915 & 1.641 & 6.599 \\
\shortstack[l]{Peak dynamic GPU\\(MiB)} & 1379.940 & 1369.330 & 1503.615 \\
\shortstack[l]{Persistent analytic\\state (MiB)} & 56.590 & 25.227 & 156.817 \\
\bottomrule
\end{tabular*}
\end{minipage}\par\medskip

Table~\ref{tab:app_efficiency_compute} compares the three analytic methods under the same stream. The frozen analytic reference uses 768-dimensional pooled HuBERT-ECG features, whereas TRACE constructs a 1280-dimensional frozen multi-view representation. The additional fixed features increase extraction time and analytic-state storage, while preserving replay-free updates without gradient-trained backbone parameters.

\subsection{Persistent Storage and Replay Accounting}

The label-wise analytic head maintains separate statistics for each revealed label, including $G_{t,c}\in\mathbb{R}^{d\times d}$. Its leading persistent-state complexity is $O(Cd^2)$, not that of a single shared Gram matrix. In the reported PTB-XL/HuBERT-ECG configuration ($d=1280$, $C=23$), the measured persistent analytic state is $156.817$ MiB. This excludes the shared backbone checkpoint and temporary solver tensors. Historical ECG records and sample-level feature batches are not retained for replay during continual learning.

\section{Appendix J: Hyperparameters}
\label{app:hyperparameters}

For each PTM--dataset combination, TRACE hyperparameters were selected using a pre-specified validation search. Test data were used only for final evaluation. One configuration was fixed across all label orders and sessions of a PTM--dataset setting; the feature views, revealed-label protocol, and statistic updates were not changed during continual learning.

The searched quantities were Capacity, $\alpha$, $\lambda$, $z_{\max}$, $\gamma$, and the Rank-TBR clipping factor $\kappa$. Capacity determines the four frozen branch dimensions. For HuBERT-ECG, capacity 1.0 uses branch dimensions $512/256/256/256$ ($d_\Phi=1280$), whereas capacity 0.5 uses $256/128/128/128$ ($d_\Phi=640$). ECG-FM capacity 1.0 uses $d_\Phi=3840$. LOR searches 31 evenly spaced values in $[-z_{\max},z_{\max}]$. Rank-TBR parameters control its default decision displacement. The selected configurations are reported in Tables~\ref{tab:app_hubert_hparams} and~\ref{tab:app_ecgfm_hparams}.

\par\medskip
\noindent\begin{minipage}{\columnwidth}
\centering
\captionof{table}{Validation-selected HuBERT-ECG configurations.}
\label{tab:app_hubert_hparams}
\small
\setlength{\tabcolsep}{2pt}
\begin{tabular*}{\linewidth}{@{}l@{\extracolsep{\fill}}rrrrrr@{}}
\toprule
\textbf{Dataset} & $d_\Phi$ & $\alpha$ & $\lambda$ & $z_{\max}$ & $\gamma$ & $\kappa$ \\
\midrule
PTB-XL & 1280 & 0.65 & 0.0025 & 1.0 & 0.50 & 2.5 \\
Georgia & 640 & 1.00 & 0.0100 & 1.5 & 0.75 & 2.5 \\
ECG-Arrhythmia & 1280 & 1.00 & 0.0250 & 1.5 & 0.50 & 2.5 \\
\bottomrule
\end{tabular*}
\end{minipage}\par\medskip

\par\medskip
\noindent\begin{minipage}{\columnwidth}
\centering
\captionof{table}{Validation-selected ECG-FM configurations.}
\label{tab:app_ecgfm_hparams}
\small
\setlength{\tabcolsep}{2pt}
\begin{tabular*}{\linewidth}{@{}l@{\extracolsep{\fill}}rrrrrr@{}}
\toprule
\textbf{Dataset} & $d_\Phi$ & $\alpha$ & $\lambda$ & $z_{\max}$ & $\gamma$ & $\kappa$ \\
\midrule
PTB-XL & 3840 & 1.00 & 0.0500 & 1.0 & 0.25 & 5.0 \\
Georgia & 3840 & 0.65 & 0.0250 & 1.0 & 0.50 & 2.5 \\
ECG-Arrhythmia & 3840 & 0.65 & 0.0100 & 1.0 & 0.25 & 2.5 \\
\bottomrule
\end{tabular*}
\end{minipage}\par\medskip

\clearpage

\end{document}